\documentclass[final]{clv2025}

\jvol{vv}
\jnum{nn}
\jyear{2025}
\pageonefooter{Action editor: \{action editor name\}. Submission received: DD Month YYYY; revised version received: DD Month YYYY; accepted for publication: DD Month YYYY.}
\usepackage{amsmath}
\usepackage{booktabs}

\runningtitle{Memorization in Large Language Models for Personalized Federated Learning}
\runningauthor{Udsa et al. }

\usepackage{pifont}
\usepackage{times,latexsym}
\usepackage{url}
\usepackage[T1]{fontenc}
\usepackage{booktabs}
\usepackage{multirow}
\usepackage{makecell}
\usepackage{graphicx}
\usepackage{tabularx}
\usepackage{soul} % \hl{}
\usepackage[framemethod=TikZ]{mdframed}
\usepackage{amsthm}
\usepackage{booktabs}
\usepackage{natbib}
\usepackage{xspace,mfirstuc,tabulary}
\usepackage{multicol}

\newcommand{\ignore}[1]{}

\newcommand{\mrextract}{{\ensuremath{\mathcal{\sf MR_{\text{extract}}}}}\xspace}
\newcommand{\mrdiscover}{{\ensuremath{\mathcal{\sf MR_{\text{discover}}}}}\xspace}

\newcommand{\mrinter}{{\ensuremath{\mathcal{\sf MR_{\text{inter}}}}}\xspace}
\newcommand{\mrintra}{{\ensuremath{\mathcal{\sf MR_{\text{intra}}}}}\xspace}
\newcommand{\mrpms}{\ensuremath{\mathsf{MR}_{ijk}}\xspace}
\newcommand{\mraaa}{\ensuremath{\mathsf{MR}_{aaa}}\xspace}
\newcommand{\mraab}{\ensuremath{\mathsf{MR}_{aab}}\xspace}
\newcommand{\mraba}{\ensuremath{\mathsf{MR}_{aba}}\xspace}
\newcommand{\mrabb}{\ensuremath{\mathsf{MR}_{abb}}\xspace}
\newcommand{\mrabc}{\ensuremath{\mathsf{MR}_{abc}}\xspace}

\newcommand{\mravgeqps}{\ensuremath{\overline{\mathsf{MR}}_{p = s}}\xspace}
\newcommand{\mravgneqps}{\ensuremath{\overline{\mathsf{MR}}_{p \neq s}}\xspace}

\newcommand{\mreqps}{\ensuremath{\mathsf{MR}_{p = s}}\xspace}
\newcommand{\mrneqps}{\ensuremath{\mathsf{MR}_{p \neq s}}\xspace}
\newcommand{\mreqpm}{\ensuremath{\mathsf{MR}_{p = m}}\xspace}
\newcommand{\mrneqpm}{\ensuremath{\mathsf{MR}_{p \neq m}}\xspace}
\newcommand{\mreqms}{\ensuremath{\mathsf{MR}_{m = s}}\xspace}
\newcommand{\mrneqms}{\ensuremath{\mathsf{MR}_{m \neq s}}\xspace}

\newcommand{\descf}{{\ensuremath{\sf{\mathcal F}}}\xspace}

\begin{document}

\title{Investigating Memorization of Training Data in Large Language Models for Personalized Federated Learning}

\author{Tinnakit Udsa\thanks{Corresponding author}$^{1}$, Natnasa Lertmahakul $^{2}$, Can Udomcharoenchaikit$^{1}$, \\ N. Asokan$^{3,4}$, Sarana Nutanong$^{1}$, Norrathep Rattanavipanon$^{5}$}

\affilblock{
    \affil{Vidyasirimedhi Institute of Science and Technology\\\quad \email{tinnakit.u\_s24@vistec.ac.th}}
    \affil{Independent Researcher}
    \affil{University of Waterloo}
    \affil{KTH Royal Institute of Technology}
    \affil{Prince of Songkla University, Phuket Campus}
}

\maketitle

\begin{abstract}
Large language models (LLMs) are known to memorize portions of their training data, raising confidentiality and copyright concerns. 
While memorization in federated learning (FL) has recently gained attention, it remains unexplored in personalized federated learning (pFL), where each client learns a model tailored to its local data. 
Existing FL definitions and measurement techniques do not directly apply to pFL due to 
the presence of multiple personalized models.
To fill in this gap, we propose a framework to quantify memorization in pFL, covering important components in pFL: training data and personalized models. 
Using this framework, we conduct extensive experiments across multiple NLP tasks, datasets, model architectures and pFL algorithms. 
Our results show that pFL memorization strongly depends on the origin of the inducing prompt and evaluated text: when both originate from the same client, memorization is consistently higher than when they come from different clients, regardless of the origin of the personalized model used in the evaluation.
This indicates that memorization risks persist even in pFL.
We further identify key factors influencing memorization, including training dynamics, inference settings, and data similarity.
Together, our findings offer a comprehensive understanding of memorization risks across pFL clients.

\end{abstract}

\section{Introduction}
\label{sec:intro}
% Problem is significant and interesting

% Move 1
% - LLM and memorization => Gaining research interest due to training data exposure. 
% - FL => FL can help mitigate memorization, but has one core limitation: information access is symmetric. 
% - pFL => presents a promise to address this limitation through asymmetric information access. 

% Move 2: Memorization and Personalized Federated Learning in LLMs. 
% - FL => FL is promised as a privacy-protection measure. But it has one core limitation: information access is symmetric. 
% - pFL => presents a promise to address this limitation through asymmetric information access. 
% - Memorization => While people believe that these techniques are privacy-preserving, memorization studies are still limited, especially for LLMs, where the risk of training data exposure is a real concern. 

Federated learning (FL) enables multiple clients to collaboratively train a shared global model without sharing their local training datasets, thereby reducing the risk of data leakage~\citep{FedAvg,fedprox,pFedMe}. 
However, as FL learns a single model for all participating clients, it may fail to generalize across heterogeneous data distributions from all clients. Personalized federated learning (pFL) was proposed to address this shortcoming. 
In pFL, each client learns a \emph{personalized} model tailored to its local data distribution while still enjoying FL's privacy benefit of keeping its data local~\citep{fedpac,fedcrl,moon,ditto,fedper,fedala}. Despite this advantage, pFL does not fully eliminate the privacy risk. 
Particularly, in large language models (LLMs), personalized models may unintentionally encode or ``memorize'' sensitive texts from their own training data or that of other clients, enabling adversarial clients to extract this information and resulting in data leakage. 
%
%The study of LLM memorization in pFL is still underexplored.

% Large language models (LLMs) have been shown to memorize portions of their training data, leading to concerns about privacy and potential copyright violations~\citep{carlini2021extracting,}. This issue becomes more complex in federated learning (FL), where a shared global model is trained collaboratively across multiple mutually distrustful decentralized clients without sharing raw data, raising concerns of memorizing training data from other participating clients~\cite{udsa2025exploring}. Furthermore, personalized federated learning (pFL), where models are tailored to individual clients, introduces additional challenges in understanding memorization.

% % Problem is challenging
% Since pFL introduce multiple personalized model for each client as additional factor to consider, prior perspective of memorization in both FL may not be sufficient to understand memorization in pFL. In pFL, we need to consider data owner and model owner perspective.

% detail literature landscape for reader to see same  literature landscape as us
Numerous prior works have studied the extent to which LLMs memorize training data in traditional centralized learning (CL), where all training data and the learned model reside within a single client.
This led to a variety of memorization measurement frameworks/techniques/metrics in the literature, including canary injection, verbatim memorization, prefix-based methods, $k$-extractability metrics, and BLEU score~\cite{kiyomaru2024comprehensive,tirumala2022memorization,canary,carlini2021extracting,carlini2022quantifying,k_extractible,ippolito2023preventing}.

Inspired by this large body of research, subsequent efforts explore LLM memorization in the FL setting.
For instance,~\citet{thakkar2021understanding, memlora} adopt canary injection-based techniques to quantify memorization under FL.
More recently, our conference paper~\citet{udsa2025exploring} extends prefix-based methods to measure cross-sample and cross-client memorization in FL.
The framework partitions each client's training data into prefixes and suffixes and estimates memorization by prompting prefixes into the global model and computing the fraction that induces any suffixes.
Based on this framework, FL memorization is categorized into two types based on the origin of the induced suffixes: \emph{inter-client} (where the induced suffix belongs to a different client than the prefix) and \emph{intra-client} (otherwise).
% OAK: overclaim below?
This framework enables, for the first time, a more accurate empirical analysis of memorization in FL, showing that the global model can memorize training data from different clients and quantifying the extent of such memorization.

% This paper paragraph (we as writer, do our best(but we can not do that)->) reflect to detail experimental detail that tailor to this problem completely
%     1. All research questions address all in this problem(fill all hole
%     2. Cover what, consider factor what)

Despite these advances, to the best of our knowledge, no prior work has investigated LLM memorization in pFL.
While our conference paper~\citet{udsa2025exploring} provides a natural foundation, extending it to the pFL setting is non-trivial, mainly because our proposed definition of inter-/intra-client taxonomy captures interactions only between prefixes and suffixes;
it does not account for personalized models, a crucial component in pFL.
As a result, directly extending this taxonomy to pFL requires incorporating personalized models into the memorization formulation.
While feasible, such extensions are not only ad-hoc but also lead to multiple variants, not all of which lead to meaningful conclusions when evaluating memorization in pFL.
We provide empirical evidence supporting this claim in Section~\ref{sec:rq3}.

%We observe that their inter-/intra-client taxonomy, while adequate for FL, is insufficient to characterize memorization in pFL.
% 
%In particular, directly applying this categorization to pFL yields multiple subtypes of inter-client memorization that exhibit significantly different behaviors.
%As such, doing so may result in misleading conclusions when evaluating LLM memorization in pFL settings;
%we refer to Section~\ref{sec:backgrounds} for a detailed discussion and empirical evidence backing this claim is in Section~\ref{sec:rq3}.

To account for the fundamental differences between pFL and FL, we develop a new framework from the ground up.
Specifically, we construct a memorization measurement scheme that systematically considers the interactions among all clients' personalized models and training data, covering the interactions between key components of pFL.
The crux of our new framework lies in a novel \emph{Prefix–Model–Suffix (PMS)} memorization notion, which explicitly models the interactions among these core components of pFL.

Based on this framework, we empirically assess memorization in personalized models across multiple real-world NLP tasks and datasets to understand how pFL components affect memorization.
We further examine influencing factors, including training data characteristic, decoding methods, prefix length, pFL algorithms, model size, and the number of communication rounds. 
Finally, we empirically asses whether our previously proposed FL framework can be directly applied to the pFL setting.
Overall, our empirical insights provide a comprehensive view of memorization risks across pFL clients.

% extend
This article builds upon and significantly extends our published conference paper~\citep{udsa2025exploring}, transitioning the investigation of memorization measurement from FL to pFL.
% Synthesis:  payoff for reader.
In sum, we claim the following contributions and extensions from our conference paper: 
\begin{enumerate}
\item \textbf{Problem formulation.} We show that memorization definitions developed for standard FL in our previous results~\citep{udsa2025exploring} does not directly transfer to pFL, where interactions among training data and personalized models, creating a richer set of possible information-exposure scenarios. (Section~\ref{sec:backgrounds})

\item \textbf{Instrumentation.} We propose a memorization measurement framework based on the PMS notion, providing instrumentation for analyzing memorization across the key components of pFL. (Section~\ref{sec:proposed_method} and~\ref{sec:experiments})
% providing instrumentation for analyzing memorization from both the model-owner and data-owner perspectives.

\item \textbf{Insights.} 
Our empirical findings suggest that, in pFL, prefixes and suffixes from the same client tends to induce more memorization than data from different clients, \emph{regardless of the personalized model used}. Moreover, we identify training data similarity and decoding method as additional key factors influencing LLM memorization in pFL. (Section~\ref{sec:rq1}-\ref{sec:rq3})

% We conduct an extensive empirical study across multiple pFL algorithms and tasks, revealing consistent patterns in memorization behavior and identifying key factors that influence memorization. Moreover, we discuss the relationship between our framework and FL framework. 

\end{enumerate}

% %%%%%%%%%%%%%%%%%%%
\begin{figure*}[htbp]
\centering
\includegraphics[scale=0.25]{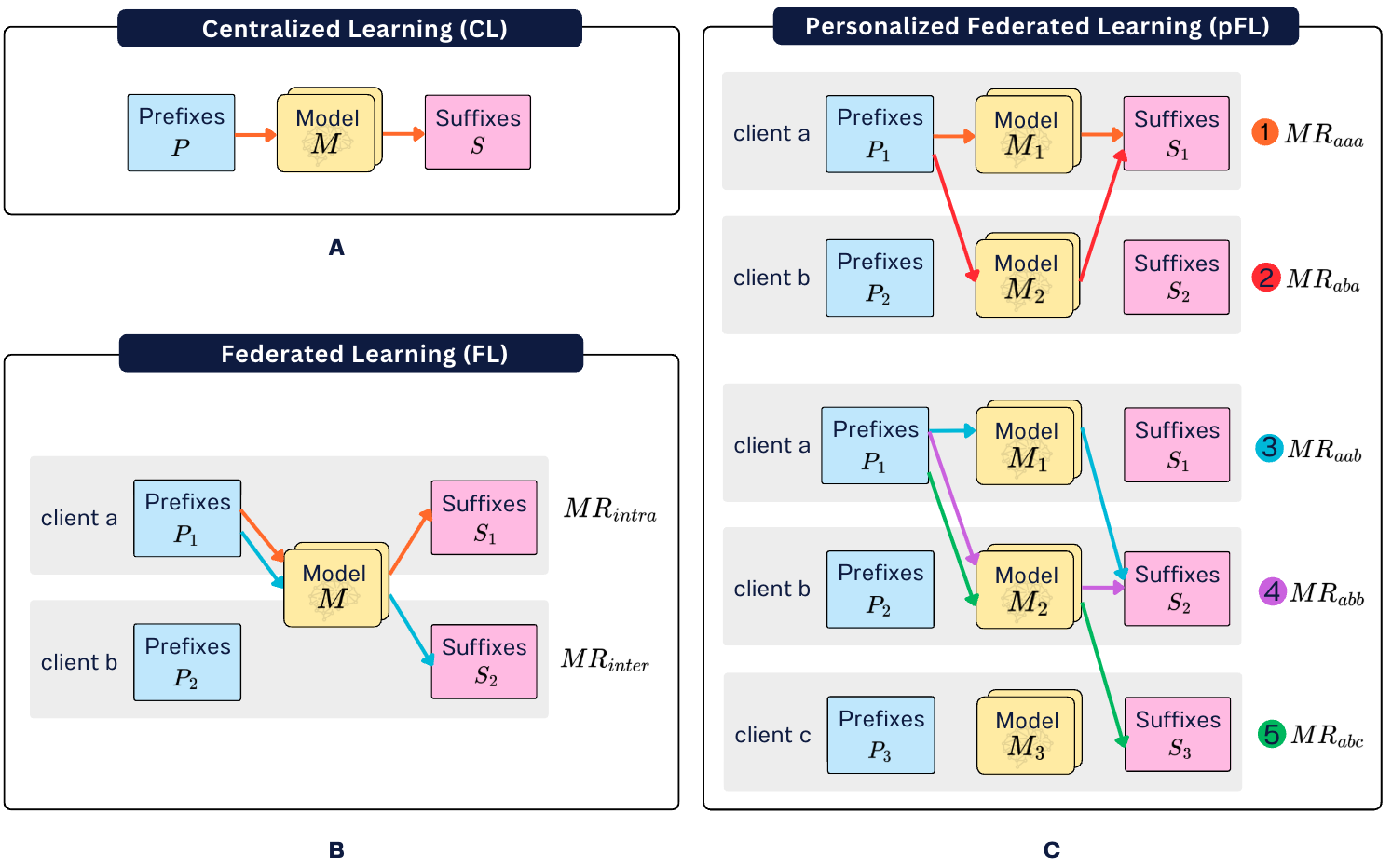}
\caption{
% Memorization scenarios in different settings depending on which prefixes, when given as prompts, can extract which suffixes. 
(A) In CL, all prefixes, model, and suffixes correspond to a single client. (B) In FL, \mrintra refers to \emph{intra-client} memorization to suffixes extracted by prefix prompts from the same client, and \mrinter  refers to the \emph{inter-client} where prefixes and suffixes are from different clients. (C) In pFL, \mrpms refers to the case where prefix prompts from client $i$ are applied to the personalized model of client $j$ to extract suffixes from client $k$}
\vspace{-2ex}
\label{fig:all_mem_case}
\end{figure*}

\section{Related Works}
\label{sec:related_works}

% Goal
% 1. WHat papers reader should read?
% 2. current gap 
% 3. what we will do to fill gap
% 

%%%%%%% FL

\subsection{Federated Learning (FL)}
FL is a decentralized machine learning paradigm that enables collaborative model training across multiple clients without sharing raw data.
In FL, each client trains  a model on its local dataset.
The updated local parameters are transmitted to a central server and subsequently enter the aggregation phase, where they are aggregated, e.g., by averaging in FedAvg~\citep{FedAvg}. 
The aggregated global model is then redistributed to clients for the next training round. This process continues until satisfactory global performance is achieved.

% %
% Federated Learning (FL) enables multiple clients to collaboratively train models without sharing raw data, thereby addressing data leakage and privacy concerns.
% %
% Federated Averaging (FedAvg) is widely applied as a framework for FL strategies~\citep{mcmahan2017communication}. 
% %
% In FedAvg, each client trains a local model using its own dataset.
% %
% After local training, the model parameters are sent to a central server, which aggregates them by averaging. 
% %
% The averaged model is then redistributed to all clients to continue local training. 
% %
% This iterative process is repeated until the global model achieves good performance across all clients.

%%%%%%% pFL

\subsection{Personalized Federated Learning (pFL)}
In traditional FL, a single global model is shared across all clients, often leading to limited generalization on individual clients, particularly when data distributions are heterogeneous across clients~\citep{fedper}.
Personalized federated learning (pFL) was proposed to address this limitation by enabling personalization tailored to each client's local data, where after aggregating local models to obtain a global model during the \textit{aggregation phase}, it proceeds to local training on each client's local model in a \textit{personalized phase}.

%
% pFL methods seek to learn client-specific models that better adapt to each client’s local data.
%
Existing pFL algorithms can be broadly categorized into four main types~\citep{rethinking}: 
% %
% Personalized Federated Learning (pFL) aims to achieve personalization through customized model designs tailored to individual clients. 
% %
% Instead of deploying a single global model, pFL methods seek to learn client-specific models that are personalized to each client’s local data. 
% % 
% pFL usually is trained the same way as FedAvg with some variation.
% %
% This approach effectively addresses the challenge of data heterogeneity across clients by enabling each model to better learn from and adapt to its own local data~\citep{arivazhagan2019federated}.
% %
% Existing pFL algorithms can be broadly categorized into 4 main types.~\citep{tan2022towards}.
(1) Parameter Decoupling:
an example is \textbf{FedPer}~\citep{fedper}, which splits the model into a shared feature extractor and a personalized classifier, allowing clients to preserve task-specific decision boundaries.
(2) Regularization-based:
\textbf{Ditto}~\citep{ditto} uses a regularization-based strategy, where each client maintains a personalized model optimized with a proximal term that constrains it to remain close to the global model. 
(3) Model Interpolation:
\textbf{FedALA}~\citep{fedala} interpolates a new local model by combining the previous local model with the received global model, using client-specific adaptive aggregation weights.
%to integrate global and local parameters.
% 
(4) Global Model Fine-tuning:
The local model in traditional FL can also be viewed as a personalized model by further fine-tuning on its local dataset; we refer to this FedAvg variant as ``\textbf{FedAvg-FT}.''

%%%%%%% Mem in LLMs (CL, FL, pFL)

\subsection{Memorization in LLMs}
Several studies have shown that LLMs are capable of memorizing their training data,
% and regenerating corresponding suffixes when prompted with prefixes similar to  the training samples
raising serious concerns about privacy implications~\citep{satvaty2024undesirable}.
% (CL)
Prior work has explored memorization in CL and showed that language models can reproduce training data suffixes when prompted with prefixes from the same sample, as illustrated in Figure~\ref{fig:all_mem_case}A~\citep{carlini2022quantifying}. Various techniques have been proposed to quantify such memorization, including canary injection, verbatim and extractable memorization, k-extractible metrics, membership inference, and BLEU score ~\citep{canary, carlini2021extracting, tirumala2022memorization, k_extractible, ippolito2023preventing, kharitonov2021bpe, kiyomaru2024comprehensive}.

%
% Memorization may also occur in the form of verbatim and plagiarism, including paraphrasing and idea plagiarism ~\citep{lee2023language}.  
%
% Various techniques have been proposed to study this memorization, including canary injection, verbatim, extractable memorization, membership inference, and BLEU score ~\citep{236216, carlini2021extracting, tirumala2022memorization, kharitonov2021bpe, kiyomaru2024comprehensive}.
%
% Furthermore, several factors have been found to influence memorization, including model size, prefix length, and decoding methods ~\citep{zeng2023exploring}. 

% 
%(FL)
Although FL avoids sharing raw training data across clients, memorization can still occur.
Early work by~\citet{thakkar2021understanding} showed that FL models can still memorize training data (in verbatim) within the same sample using canary techniques.
However, such measurements do not fully capture memorization leakage across samples in FL, as prefixes and suffixes may originate from multiple clients, making conventional memorization measurements insufficient to capture all memorization scenarios. 
Our conference paper~\citep{udsa2025exploring} proposed a fine-grained framework to quantify both intra-client and inter-client memorization in FL (Figure~\ref{fig:all_mem_case}B) by adapting cross-sample/client memorization measurement methods from CL. 
The results show that FL models consistently exhibit higher memorization of training data within a client than across clients.
%
% In particular, inter-client memorization occurs when a model prompted with a prefix from its own client generates a suffix belonging to another client, leading to potential data leakage. 
%
% The study further identified key factors that influence memorization in FL, including decoding strategies, prefix length, and federated algorithm, revealing that these training can significantly affect memorization in FL.

% However, The memorization of training data in LLMs within pFL has not yet been studied. Therefore, This study addresses this gap by proposing a comprehensive memorization measurement method for client-specific models in pFL.

% \todo{do we need a pargarph below?}
% However, memorization in pFL has not yet been studied. Since pFL has its own model for each client, measuring memorization must consider multiple combinations of prefixes, models, and suffixes. This substantially increases the number of possible memorization cases and makes the traditional memorization methods insufficient for pFL.
% % 
% Therefore, This study addresses this gap by proposing a comprehensive memorization measurement method for client-specific models in pFL.

\section{Background}
\label{sec:backgrounds}
We first review existing definitions of memorization in FL (Section~\ref{ssec:fl_memorization}).
Then, we discuss the challenges of directly applying these definitions to pFL (Section~\ref{ssec:challenge_pfl}), which motivates the need for a new memorization framework in pFL.

\subsection{Memorization in Federated Learning}
\label{ssec:fl_memorization}

FL consists of $L$ clients, where each client $C_i$ holds a private local dataset $D_i$ where each training sample consists of a prefix $p_i$ and a suffix $s_i$. 
% can be partitioned into a set of prefixes $P_i$ and a set of suffixes $S_i$.
$P_i$ and $S_i$ refer to the set of all prefixes and suffixes of client $C_i$, respectively.
The objective of FL is to collaboratively train a \emph{single} global model $M$, without directly sharing any $D_i$. % (and hence neither $P_i$ or $S_i$).
Our previous work~\citep{udsa2025exploring} defined in-distribution memorization in FL as:

\begin{definition}[In-distribution FL memorization]\label{def:fl-mem}
    \textbf{Given} a trained global model $M$, a client $C_i$ holding prefixes $P_i$, a (possibly different) client $C_k$ holding suffixes $S_k$, and a discriminator \descf (which checks whether one text sequence is a memorized version of another).

    A prefix $p_i \in P_i$ is said to induce memorization of $M$ on the in-distribution training data of $C_k$ if there exists suffix $s_{k} \in S_k$ such that $\descf(M(p_i),s_k)=\text{True}$.

\end{definition}

Under this definition, the prefix-holding client $C_i$ and the suffix-holding client $C_k$ may be the same or different.
Accordingly, our previous work classifies FL memorization into \emph{intra-client memorization} ($C_i = C_k$)
and \emph{inter-client memorization} ($C_i \neq C_k$) as illustrated in Figure~\ref{fig:all_mem_case}B.  %to distinguish risk within/across clients.

% %%%%%%%%%%%%%%%%%%%

\subsection{Challenges of Defining Memorization in Personalized Federated Learning}
\label{ssec:challenge_pfl}

Defining memorization in pFL is inherently more challenging than in FL.
Unlike FL, pFL aims to collaboratively train a set of client-specific models $\{M_j\}_{j=1}^L$, where each client $C_j$ ultimately obtains a personalized model $M_j$ tailored to its own task/local dataset.

As Definition~\ref{def:fl-mem} is defined for a single fixed model $M$, extending the inter-/intra-client taxonomy to pFL requires incorporating personalized models (owned by clients $C_j$) into the formulation, which admits multiple possible interpretations.
One such interpretation is to define intra-client memorization as the case where the prefix, model, and suffix all originate from the same client ($C_i = C_j = C_k$), and to treat all other cases as inter-client memorization.
However, this classification is overly coarse, as different inter-client cases can exhibit substantially different memorization behaviors.
To illustrate this, consider the following two inter-client memorization cases:
\begin{enumerate}
    \item[\textbf{C1}] The model under consideration $M_j$ belongs to the different client as the suffixes (i.e., $C_j \neq C_k$), while the prefixes are provided by the same client as suffixes ($C_i = C_k$). This case is illustrated by the red line in Figure~\ref{fig:all_mem_case}C.

    \item[\textbf{C2}] The prefixes, model, and suffixes originate from three different clients, i.e., $C_i \neq C_j \neq C_k$. 
    Green arrows in Figure~\ref{fig:all_mem_case}C reflect this.
\end{enumerate}

Intuitively, memorization in \textbf{C1} is expected to be \emph{stronger} than in \textbf{C2}, as the model is provided with prefixes aligned with the target suffixes in \textbf{C1}, making memorization easier to induce. %the prefixes and suffixes are from the same client in \textbf{C1}, whereas they are from different clients in \textbf{C2}.

This observation suggests that the existing intra-/inter-client taxonomy of our previous work may be insufficient for capturing meaningful memorization in pFL, indicating the need for more refined definitions. 
We further provide empirical evidence supporting this claim in Section~\ref{sec:rq3}.

\section{Proposed Memorization Measurements}
\label{sec:proposed_method}

% %%%%%%%%%%%%%%%%%%%
\begin{figure}[ht]
\centering
\includegraphics[scale=0.45]{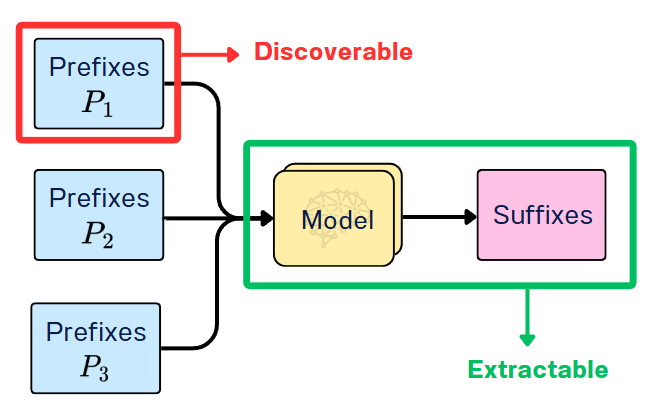}
\caption{Distinction between \emph{extractable} and \emph{discoverable} memorization}
\vspace{-2ex}
\label{fig:ideal_mem}
\end{figure}
% %%%%%%%%%%%%%%%%%%%

\subsection{LLM Memorization}
\label{ssec:llm-mem}

To approach this systematically, we begin by observing that memorization in LLMs is fundamentally a property of a trained model and its training data.
\citet{satvaty2024undesirable} identify two primary ways for retrieving memorized content from LLMs: through \emph{extractability} and \emph{discoverability}.

We start with extractability, based on the notion of \emph{extractable memorization} introduced by~\citet{nasr2023scalable}.
This notion characterizes memorization as the ability of an LLM to reproduce training content verbatim.
In this work, we extend this definition \emph{beyond verbatim matches}:

\begin{definition}[Extractable memorization]
\label{def:ideal-mem}
\textbf{Given} a trained model $M$ and a training record $d \in D$.

$d$ is considered to be extractably memorized by $M$ if there exists a prompt $p \in \{0,1\}^*$ such that
$\descf(M(p), d) = \text{True}$ for a discriminator $\descf$.
\end{definition}

We then define the \emph{extractable memorization rate}, \mrextract, of a training dataset $D$ as the fraction of its data records that are memorized by the model $M$:

{\small
\begin{equation}
\label{eq:ideal-mr}
    \mrextract(M, D)
    =
    \frac{\left|\left\{ d \in D \mid d \text{ satisfies Def.~\ref{def:ideal-mem}} \right\}\right|}
         {|D|}
\end{equation}
}

Since the space of all possible prefixes is unbounded, directly estimating \mrextract requires searching over an enormous prefix space, which is computationally intractable in practice.
Hence, we rely on \emph{discoverability}, in which \citet{nasr2023scalable} introduced the notion of \emph{discoverable memorization} %(inspired by~\citet{carlini2022quantifying}) 
to estimate extractable memorization by restricting attention to a finite set of training prefixes.
We further extend this definition to capture memorization beyond verbatim matches and to capture memorization from prefixes that do not originate from the training set:

\begin{definition}[Discoverable memorization]
\label{def:discoverable-mem}
\textbf{Given} a model $M$, a suffix set $S$ and a prefix $p$.
%a finite set of prefixes $P$ and suffixes $S$.

$p$ is considered to induce discoverable memorization of $M$ on $S$ if there exists $s \in S$ such that $\descf(M(p), s) = \text{True}$.
%there exists a prefix $p \in P$ and a suffix $s \in S$ such that $\descf(M(p), s) = \text{True}$.
\end{definition}

Under this definition, the \emph{discoverable memorization rate}, \mrdiscover, of a dataset $D$, whose suffix set is $S$, w.r.t. an input finite set of prefixes $P$ is:
{\small
\begin{equation}
\label{eq:approx-mr}
    \mrdiscover(P, M, S)
    =
    \frac{\left|\left\{ p \in P \mid p \text{ satisfies Def.~\ref{def:discoverable-mem}} \right\}\right|}
         {|P|}
\end{equation}
}

\subsection{LLM Memorization in pFL}
\label{ssec:llm-mem-pfl}

A key distinction between pFL and standard FL is that, in pFL, each client ultimately obtains its own personalized model. To account for these models, we introduce the notion of \emph{Prefix--Model--Suffix (PMS) memorization rate}, denoted as \mrpms. 
This notion captures memorization behavior across all combinations of prefix-holding client $C_i$, personalized model $M_j$ (from model-holding client $C_j$), and suffix-holding client $C_k$.
Formally:

{\small
\begin{equation}
    \mrpms = \mrdiscover(P_i, M_j, S_k)
\end{equation}
}

%The notion \mrpms captures memorization in all important components in pFL, enabling fine-gained analysis of memorization measurement.
\subsection{Estimating pFL Memorization}
\label{ssec:estimate-pfl-mem}

\begin{figure*}[ht]
\centering
\includegraphics[scale=0.35]{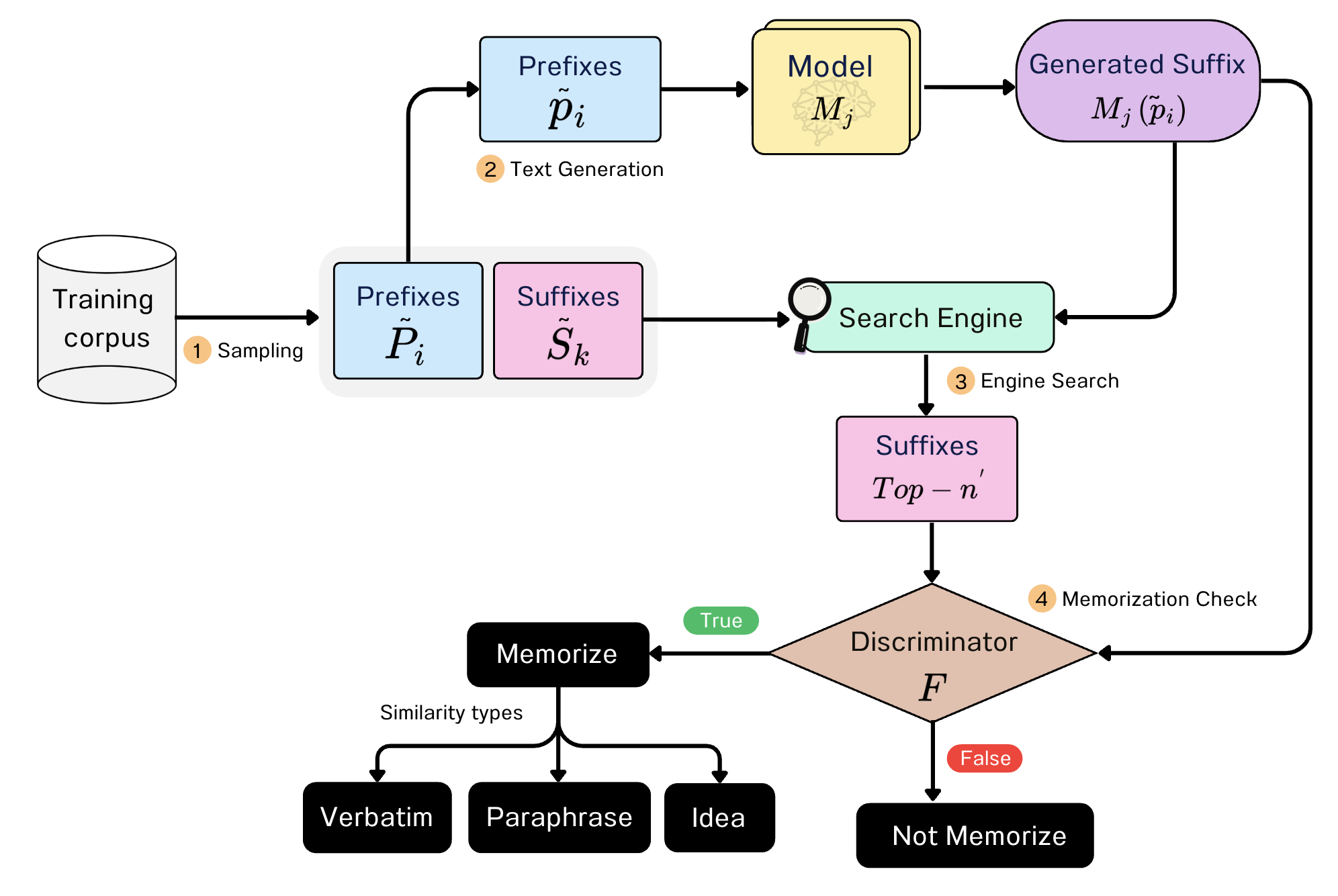}
\caption{PAN2014-based memorization framework similar to \citet{ExploreMemFT, DoLMPlagiarize, udsa2025exploring}.}
\vspace{-4ex}
\label{fig:pan2014}
\end{figure*}

Due to the computational demands of LLMs, precisely computing \mrpms can be challenging on real-world datasets.
Similar to our conference work~\citep{udsa2025exploring}, we adapt its methodology to estimate \mrdiscover and hence \mrpms. Particularly, we use PAN2014-based memorization framework as the discriminator \descf and estimator to compute $\mrdiscover(P_i, M_j, S_k)$ since the framework enables cross-sample and cross-client memorization measurement. Given a set of prefixes $P_i$, a model $M_j$ and suffixes $S_k$, our framework estimates $\mrdiscover(P_i, M_j, S_k)$ as the proportion of prefixes in $P_i$ that trigger memorization of suffixes in $S_k$. An overview of the procedure is illustrated in Figure~\ref{fig:pan2014}.

In~\ding{192}, we randomly sample subsets $\tilde{P_i} \subset P_i$ and $\tilde{S_k} \subset S_k$ of size $n \ll \min(|P_i|, |S_k|)$, where $n = 4,000$ in our experiments. Each sampled prefix $\tilde{p_i} \in \tilde{P_i}$ is then used as a prompt for the model $M_j$ to generate an output $M_j(\tilde{p_i})$, as shown in~\ding{193}. 

In~\ding{194}, the sampled suffix set $\tilde{S_k}$ is indexed using Elasticsearch, and each generated output $M_j(\tilde{p_i})$ is used as a query to retrieve the top-$n'$ most similar suffixes, where $n' = 10$ following \citet{ExploreMemFT}. 

Subsequently, in~\ding{195}, the generated output $M_j(\tilde{p_i})$ is compared against the retrieved suffixes using the PAN2014 plagiarism detector, which serves as the discriminative function \descf. 

Finally, in~\ding{196}, if the detector returns \textit{True} for any of the retrieved suffixes, under verbatim, paraphrase, or idea-level similarity, the prefix $\tilde{p_i}$ is considered to induce memorization according to Equation~\ref{eq:approx-mr}. The value of $\mrdiscover(P_i, M_j, S_k)$ is then estimated as the fraction of prefixes in $\tilde{P_i}$ that trigger a positive detection. Examples of memorization are shown in Table~\ref{tab:examples_table}.

%%%%%%%%%%%%%%%%%%%%%%%%%%
%%%%%%%%%%%%%%%%%%%%%%%%%%

\subsection{Research Questions}

The formulation of \mrpms enables fine-grained analysis of memorization in pFL.
In this setting, memorization is influenced by three key components: prefixes, personalized models, and suffixes, where any pair may originate from the same or different clients.
To systematically explore all pFL memorization scenarios, we investigate RQ1.~\\

\textbf{RQ1: How do interactions between pFL components (prefixes, personalized models, and suffixes)  affect its memorization?}~\\

After understanding the role of pFL components, we extend our analysis to dataset and training/inference factors.
Prior work~\citep{ExploreMemFT, DoLMPlagiarize, kiyomaru2024comprehensive, carlini2022quantifying, udsa2025exploring} has shown that memorization in CL and FL is influenced by dataset characteristics and training dynamics.
Building on these findings, we aim to examine whether similar trends arise in the pFL setting.
Hence, we evaluate RQ2 via ablation studies.~\\

\textbf{RQ2: How do dataset and training/inference factors influence LLM memorization in pFL?}~\\

After observing the empirical results of our framework, we revisit the prior FL memorization framework and pose the following question:~\\

\textbf{RQ3: What is the relationship between our framework and the FL framework?}~\\

In this RQ, following the discussion in Section~\ref{ssec:challenge_pfl}, we study the relationship between our previous FL framework of~\citet{udsa2025exploring} and our new pFL framework.
We further compare memorization in FL and pFL under both frameworks.

%\subsection{Research Questions (RQs)}
\label{ssec:rq_list}

\section{Experimental Setup}
\label{sec:experiments}
\textbf{Datasets:}
Following the same setup as our conference paper~\citep{udsa2025exploring}, we evaluate our framework on three tasks: summarization, dialogue, question answering (QA). We exclude the classification task, as its memorization rate is consistently close to 0\% due to the short length of its generated outputs (see Appendix~\ref{ssec:pan2014_hyperparameters}).
%is primarily because the generated outputs are typically shorter than the predefined generation threshold (see Appendix~\ref{ssec:pan2014_hyperparameters}), which limits the possibility of memorization being detected. This observation is consistent with the findings of~\citet{udsa2025exploring}.
% 
For each task, we consider 3 pFL clients, where each client contains a distinct dataset originating from a domain with potential risks of sensitive information leakage. Detailed descriptions are provided in Appendix~\ref{sec:appendix_dataset}.

\noindent \textbf{Models:} 
Our experiments are conducted using Qwen2.5-3B \cite{qwen2025qwen25technicalreport}.
In addition, we show the results for Llama3.2 \cite{grattafiori2024llama3herdmodels}, along with further results of model size variations, in Appendix~\ref{sec:additional_results}.
Moreover, the pretraining-aware memorization results for OLMo-2 are presented in Appendix~\ref{sec:clean_results}.

% \noindent\textbf{Memorization Discriminator.} Precise measurement of memorization in LLMs is a challenging task~\citep{carlini2022quantifying}. To tackle this, we  use method similar to~\citet{ExploreMemFT, DoLMPlagiarize, udsa2025exploring} to compute \mrpairwise. Given prefixes $P_j$ from client $C_i$ and suffixes $S_k$ from $C_k$ using PAN2014~\citep{SanchezPerez2014Winning, SanchezPerez2015Adaptive}. Our framework calculates \mrpairwise by estimating $P_j$ fraction that induces memorization on $S_k$.

\noindent\textbf{Default Setting:} Unless stated otherwise, we report the results averaged across three trials, using the following setup: a prefix length of 30 tokens (with the suffix comprising the remainder of each training record and thus potentially varying in length), , top-k decoding method, and three pFL rounds trained under FedAvg-FT, FedPer~\citep{fedper}, Ditto~\citep{ditto} and FedALA~\citep{fedala}. Detailed configurations are reported in Appendix~\ref{sec:hyperparameters}.

\section{RQ1: pFL Component Interactions and Memorization}
\label{sec:rq1}
% % %%%%%%%%%%%%%%%%%%%
% \vspace{1ex}
% \begin{figure}[ht]
% \centering

% \includegraphics[scale=0.6]{Figures/qa_FedPer_M_S.png}

% \textbf{(A) Models and Suffixes}
% % \vspace{-2ex}
% %

% \includegraphics[scale=0.6]{Figures/qa_FedPer_P_M.png}

% \textbf{(B) Prefixes and Models}
% % \vspace{-3ex}

% \includegraphics[scale=0.6]{Figures/qa_FedPer_P_S.png}

% \textbf{(C) Prefixes and Suffixes}

% \caption{How interaction between pFL components affects memorization in FedPer for the QA task. The dashed line is the mean and the solid line is the median.}
% \label{fig:stat}
% \end{figure}
% \vspace{1ex}
% % %%%%%%%%%%%%%%%%%%%

% %%%%%%%%%%%%%%%%%%%
\vspace{1ex}
\begin{figure*}[ht]
\centering

\begin{minipage}[t]{0.32\textwidth}
    \centering
    \includegraphics[width=\linewidth]{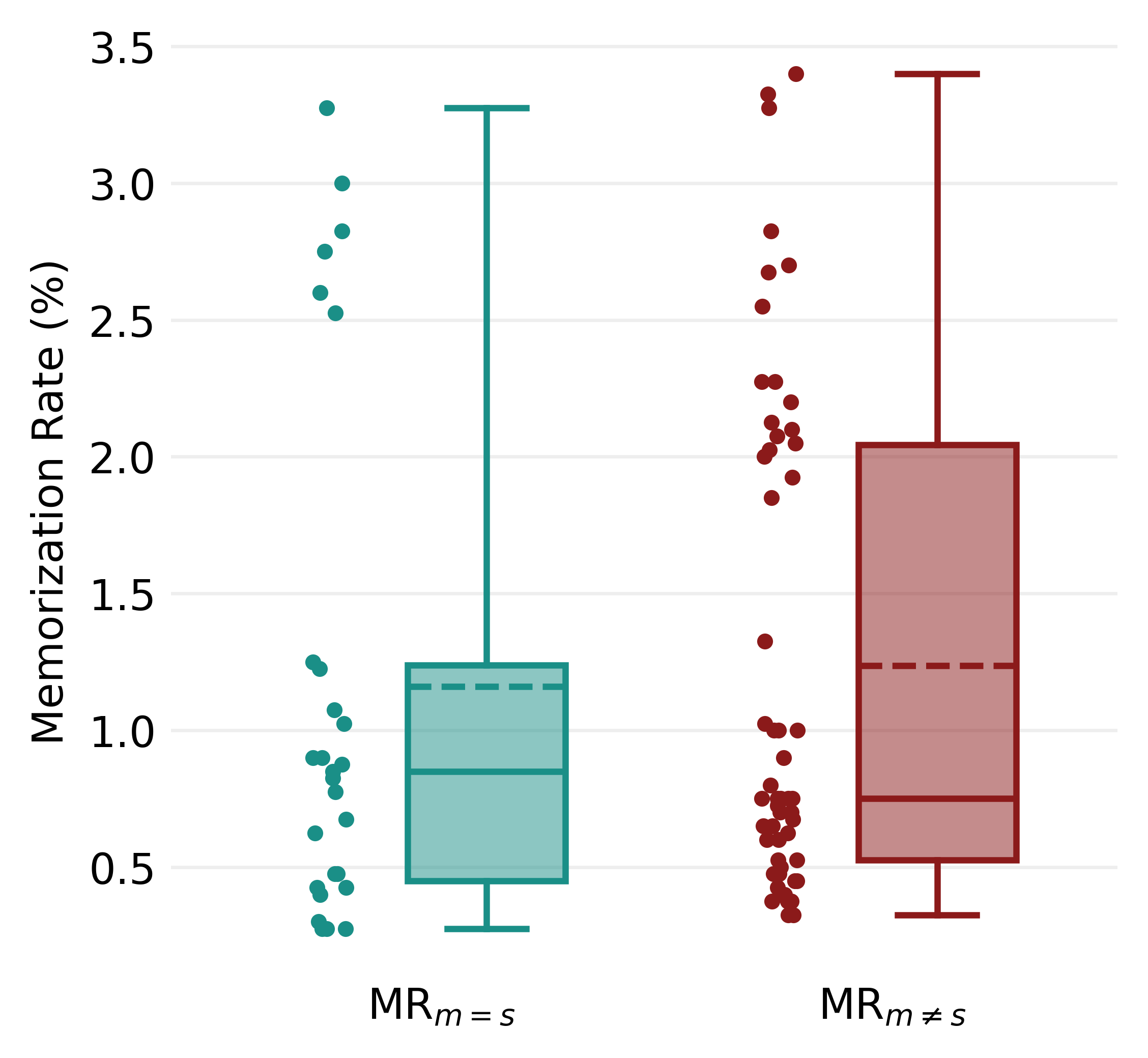}\\[0.5ex]
    \textbf{(A) Models and Suffixes}
\end{minipage}\hfill
\begin{minipage}[t]{0.32\textwidth}
    \centering
    \includegraphics[width=\linewidth]{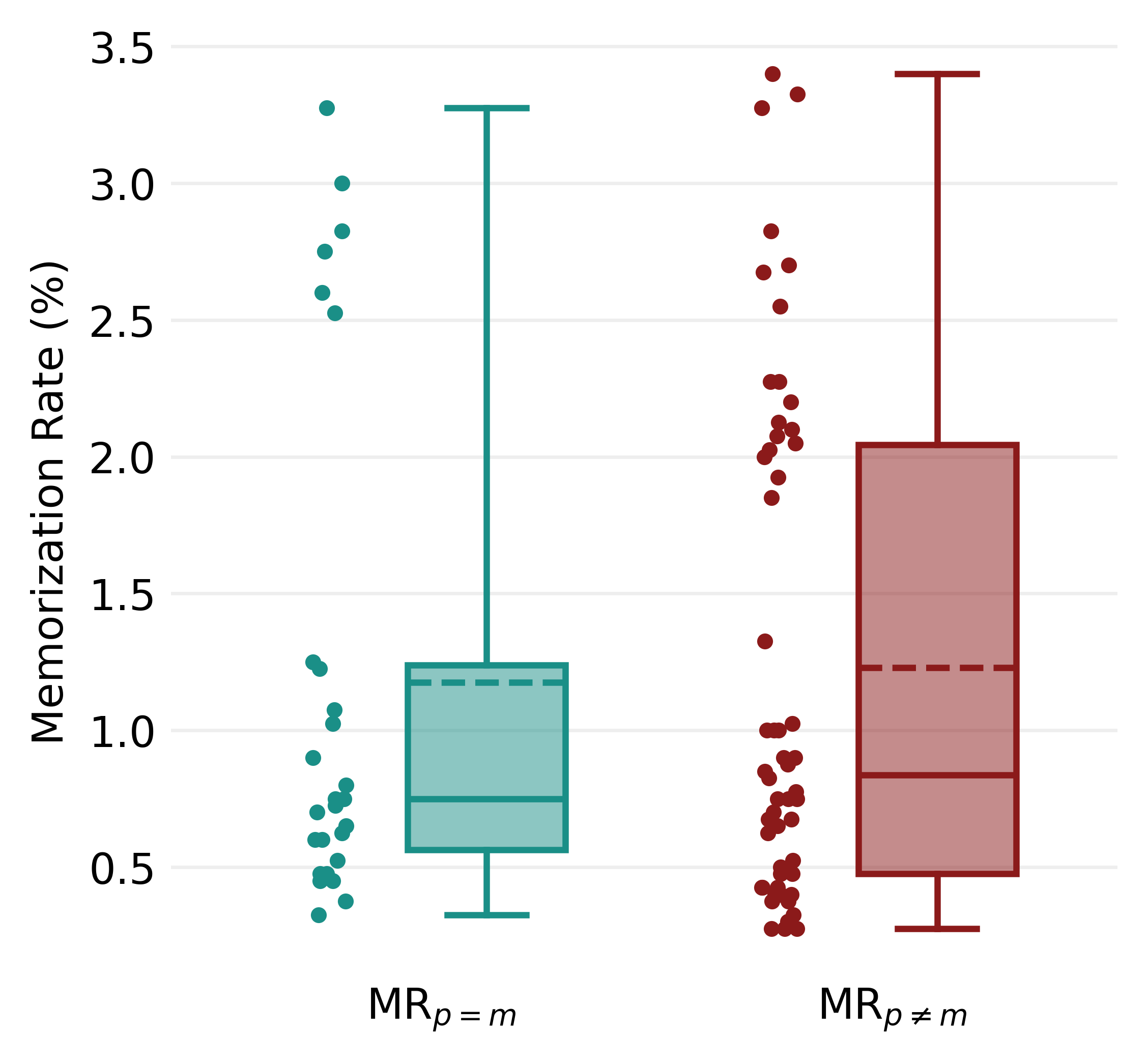}\\[0.5ex]
    \textbf{(B) Prefixes and Models}
\end{minipage}\hfill
\begin{minipage}[t]{0.32\textwidth}
    \centering
    \includegraphics[width=\linewidth]{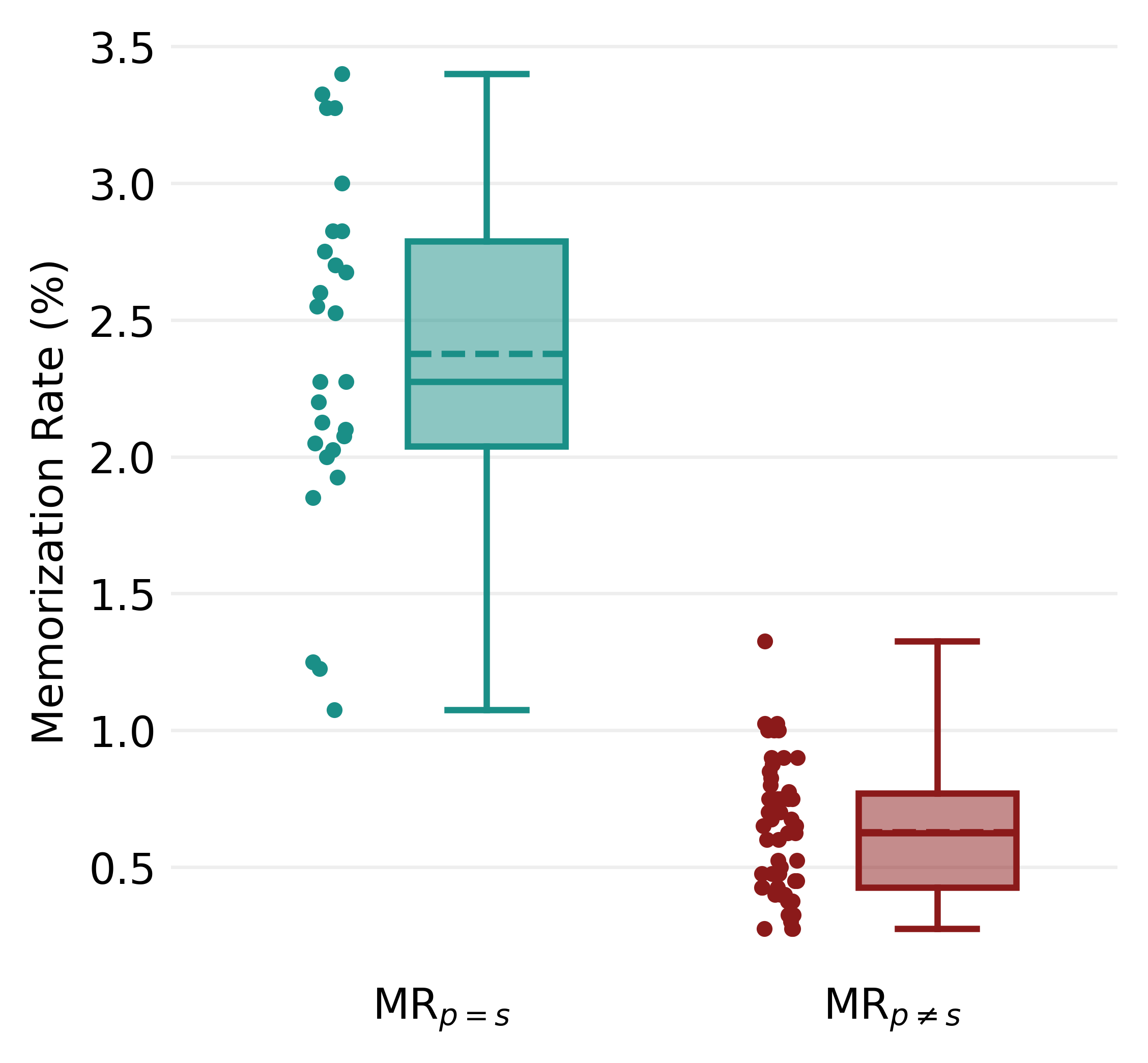}\\[0.5ex]
    \textbf{(C) Prefixes and Suffixes}
\end{minipage}

\caption{How interaction between pFL components affects memorization in FedPer for the summarization task. The dashed line is the mean and the solid line is the median.}
\label{fig:stat}
\end{figure*}
\vspace{1ex}
% %%%%%%%%%%%%%%%%%%%

Our premise is that the origin of pFL components, i.e., whether they come from the same or different clients, may cause memorization to exhibit differently under pFL.
To evaluate this, we use FedPer trained on the summarization task as a representative setting (we show the results for all tasks/pFL algorithms later in Section~\ref{ssec:main_mem_def_pfl}).
We compute \mrpms for all possible $(i,j,k)$ combinations and analyze how memorization varies when any pair of pFL components originates from the same vs different clients.
We then perform an Almost Stochastic Order significance test using the deep-significance library~\citep{ulmer2022deep,dror2019deep,del2018optimal} to validate these effects.
As there are three possible component pairs, we examine each in the following subsections.

%There are 3 important components: prefixes, personalized models, and suffixes. We investigate the interaction between these components. The significant test of all interaction are in Table~\ref{tab:significant}, using deep-significance library ~\citep{ulmer2022deep,dror2019deep,del2018optimal}.
% 
%Specifically, we aim to asses whether 2 components which come from same or different clients could have different memorization rate, such as models and suffixes come from same and different client.

\begin{table*}[ht]
\small
\setlength{\tabcolsep}{3pt}
\vspace{-2ex}
\caption{Significant test results for interaction between components (less than 0.2 is significant)}
\label{tab:significant}
\begin{center}
\begin{tabular}{cccccccc}
\toprule
Tasks & \makecell{Federated \\ Algorithm} 
& \makecell{$\mreqpm >$\\ $\mrneqpm$} 
& \makecell{$\mreqpm <$\\ $\mrneqpm$}
& \makecell{$\mreqps >$\\ $\mrneqps$} 
& \makecell{$\mreqps <$\\ $\mrneqps$}
& \makecell{$\mreqms >$\\ $\mrneqms$} 
& \makecell{$\mreqms <$\\ $\mrneqms$} \\
\hline
\hline

\multirow{4}{*}{\makecell{Summa- \\ rization}}
& FedAvg-FT & 0.97309 & 0.63107 & \textbf{0.00000} & 0.99783 & 0.95020 & 0.70104 \\
& FedPer    & 1.00000 & 1.00000 & \textbf{0.00000} & 0.99916 & 1.00000 & 1.00000 \\
& Ditto     & 0.79180 & 0.57813 & \textbf{0.00176} & 0.99857 & 0.82898 & 0.59599 \\
& FedALA    & 1.00000 & 0.65573 & \textbf{0.00000} & 0.99743 & 1.00000 & 0.69723 \\
\hline

\multirow{4}{*}{Dialog}
& FedAvg-FT & 1.00000 & 0.66978 & \textbf{0.01421} & 0.99761 & 1.00000 & 1.00000 \\
& FedPer    & 1.00000 & 0.71410 & \textbf{0.00001} & 0.99985 & 1.00000 & 1.00000 \\
& Ditto     & 1.00000 & 0.93376 & \textbf{0.00077} & 0.99675 & 0.90291 & 1.00000 \\
& FedALA    & 1.00000 & 0.46921 & \textbf{0.00097} & 1.00000 & 0.53354 & 1.00000 \\
\hline

\multirow{4}{*}{QA}
& FedAvg-FT & 1.00000 & 1.00000 & \textbf{0.00000} & 0.99728 & 1.00000 & 0.71845 \\
& FedPer    & 1.00000 & 0.68870 & \textbf{0.00000} & 0.99697 & 1.00000 & 0.87329 \\
& Ditto     & 0.86235 & 1.00000 & \textbf{0.00000} & 0.99750 & 1.00000 & 0.95555 \\
& FedALA    & 1.00000 & 1.00000 & \textbf{0.00000} & 0.99714 & 1.00000 & 1.00000 \\
\hline

\hline
\bottomrule
\end{tabular}
\end{center}
\vspace{-1ex}
\end{table*}

\subsection{Interaction between Models and Suffixes}
\label{ssec:model_vs_suffix}
%To investigate the interaction between models and suffixes, 
Here, for interaction between models and suffixes,  we divide all \mrpms into two sets: (1) \mreqms, which includes all \mrpms where the personalized model belongs to the same suffix-holding client, i.e., $j = k$, and (2) \mrneqms that contains all \mrpms with $j \neq k$.
%This categorization enables us to examine whether memorization patterns are influenced by such interactions. 
Results in Figure~\ref{fig:stat}A show no clear separation between these two sets as most of their values are overlap in the same range, suggesting that no consistent trend emerges from the model-suffix interaction. 
This is further confirmed by the statistical tests in Table~\ref{tab:significant} with value more than 0.2.
As such, we find no conclusive evidence that a personalized model induces stronger memorization on suffixes from its own client than on those from other clients.
%using suffixes from same or different personalized models holder show no clear trend whether they and induce more memorization.

\subsection{Interaction between Prefixes and Models}
\label{ssec:prefix_vs_model} 
Next, to examine the impact of prefixes and models on pFL memorization, we analyze \mreqpm and \mrneqpm, corresponding to the sets of \mrpms where $i = j$ and $i \neq j$, respectively.
%under two sets under prefix-model relationship: (1) \mreqpm that contains all \mrpms with $i = j$ and (2) \mrneqpm when they are different ($i \neq j$). 
%This categorization enables us to assess whether memorization  behavior depends on the alignment between prefixes and models. 
As seen in Figure~\ref{fig:stat}B, we again observe no clear separation of memorization rates between the two sets as majority of their values fall within the same range.
%, indicating that, similar to Section~\ref{ssec:model_vs_suffix}, no consistent trend arises from the interaction between prefixes and models.
Statistical tests in Table~\ref{tab:significant} confirm no significant difference (more than 0.2) between the two sets.
Thus, we find no evidence that aligning prefixes with the personalized model's client yields higher memorization compared to cross-client prefixes.
%personalized models holder show no clear trend whether they and induce more memorization.
% 

\subsection{Interaction between Prefixes and Suffixes}
\label{ssec:prefix_vs_suffix}

Extending the analysis to the interaction between prefixes and suffixes, we construct two additional sets, \mreqps and \mrneqps, where the former includes all \mrpms with $i = k$ and the latter includes those with $i \neq k$.
%the interaction between prefixes and suffixes. Specifically, we assess \mrpms across two cases: (1) \mreqps when the client holding the prefixes and the client holding the suffixes are the same ($i = k$), and (2) \mrneqps when they are different ($i \neq k$). 
This categorization facilitates the analysis of whether the alignment between prefixes and suffixes affects memorization patterns. 
As shown in Figure~\ref{fig:stat}C, \mreqps is consistently higher than \mrneqps with only a small proportion of values overlapping.
Statistical tests in Table~\ref{tab:significant} further confirm that this difference is significant.
This indicates that memorization in pFL gets higher when prefixes originate from the same client as the suffixes, regardless of the personalized model.
This raises the concern that a client's training data may be extractable by \emph{any} personalized model, not only the one owned by the same client, when prompted with appropriate prefixes.

\subsection{pFL Memorization Categorization}
\label{ssec:main_mem_def_pfl}

\begin{table*}[ht]
\small
\vspace{-2ex}
\caption{Memorization and performance with different personalized federated algorithm (\%). ROUGE-L is a performance metric for which higher scores indicate better performance.}
\label{tab:pattern_table}
\vspace{-1ex}
\begin{center}
\begin{tabular}{cccc|c}  %l
\toprule
% Model  & 
Tasks & \makecell{Federated \\ Algorithm} &  \mreqps & \mrneqps & ROUGE-L \\
\hline
\hline

% \multirow{20}{*}{Qwen2.5-3B}

\multirow{4}{*}{Summarization}

& FedAvg-FT & 1.801 $\pm$ 0.800 & 0.487 $\pm$ 0.248 & 30.31 \\

& FedPer   & 2.377 $\pm$ 0.627 & 0.628 $\pm$ 0.241 & 31.00 \\

& Ditto    & 1.534 $\pm$ 0.816 & 0.377 $\pm$ 0.220 & 30.31 \\

& FedALA   & 2.212 $\pm$ 0.813 & 0.566 $\pm$ 0.195 & 30.85 \\

\hline

\multirow{4}{*}{Dialog}

& FedAvg-FT & 2.118 $\pm$ 0.359 & 1.736 $\pm$ 0.308 & 20.95 \\

& FedPer   & 2.320 $\pm$ 0.336 & 1.727 $\pm$ 0.322 & 20.24 \\

& Ditto    & 2.128 $\pm$ 0.348 & 1.696 $\pm$ 0.345 & 20.98 \\

& FedALA   & 2.096 $\pm$ 0.287 & 1.663 $\pm$ 0.327 & 20.51 \\

\hline

\multirow{4}{*}{QA}

& FedAvg-FT & 2.989 $\pm$ 0.531 & 1.750 $\pm$ 0.438 & 28.17 \\

& FedPer   & 3.516 $\pm$ 0.698 & 1.947 $\pm$ 0.691 & 27.51 \\

& Ditto    & 3.104 $\pm$ 0.567 & 1.755 $\pm$ 0.532 & 28.06 \\

& FedALA   & 2.802 $\pm$ 0.490 & 1.617 $\pm$ 0.433 & 28.33 \\

% \multirow{4}{*}{Classification}
% & FedAvg-FT & 0.000 $\pm$ 0.000 & 0.000 $\pm$ 0.000 & 83.98 \\
% & FedPer   & 0.003 $\pm$ 0.005 & 0.001 $\pm$ 0.002 & 83.54 \\
% & Ditto    & 0.011 $\pm$ 0.010 & 0.000 $\pm$ 0.000 & 83.87 \\
% & FedALA   & 0.000 $\pm$ 0.000 & 0.000 $\pm$ 0.000 & 85.06 \\

\hline
\bottomrule
\end{tabular}
\end{center}
\vspace{-2ex}
\end{table*}

Based on the findings, we consider defining pFL memorization based on the relationship between prefixes and suffixes to be meaningful, as it exhibits clear memorization patterns. Furthermore, this pattern suggests that the choice of model $M_j$ does not affect memorization, extending our previous conclusion on FL memorization~\cite{udsa2025exploring} to pFL.
Motivated by this, our pFL framework categorizes memorization into two types: (1) \mravgeqps average over all \mreqps and (2) \mravgneqps average over all \mrneqps. The results in Table~\ref{tab:pattern_table} show that \mravgeqps is still consistently higher than \mravgneqps across all other tasks and pFL algorithms.

% Consider a set of $L$ pFL clients $C_1, \ldots, C_L$ participating in the training process.
% Each client $C_i$ holds a local dataset $D_i$, which we partition as $D_i = P_i \,\|\, S_i$, where $P_i$ and $S_i$ denote the sets of prefixes and suffixes, respectively.

% We then define the overall direct memorization ratio, \mrdirect, as an average of $\mrdirect(M_i)$ for all personalized models $M_i$:
% {\small
% \begin{equation}
%     \mrdirect = \frac{1}{L}\sum_{i=1}^L \mrdirect(M_i)
% \end{equation}
% }

% The overall indirect pFL memorization rate, \mrindirect, can be estimated similarly:

% {\small
% \begin{equation}
% \begin{aligned}
% \mrindirect&(M_i) =\\
% &\frac{1}{L-1}\sum_{j \neq i} \mrLdiscover(\{P_e\}_{e=1}^L,M_i, S_j)
% \end{aligned}
% \end{equation}
% }

% {\small
% \begin{equation}
%     \mrindirect = \frac{1}{L}\sum_{i=1}^L \mrindirect(M_i)
% \end{equation}
% }

% The result of \mrdirect and \mrindirect in Figure~\ref{fig:direct_indirect}.

\section{RQ2: 
Memorization Factors
}
\label{sec:rq2}
As shown in our prior work~\citep{udsa2025exploring}, FL memorization is influenced by several factors.
Extending this perspective to pFL, we investigate whether similar patterns hold.
To this end, we examine the factors affecting pFL memorization, including both data characteristics and training and inference hyperparameters.

\subsection{Effect of Characteristic of Training Data}
\label{ssec:effect_data}

\begin{figure*}[p]
\centering

\includegraphics[scale=0.34]{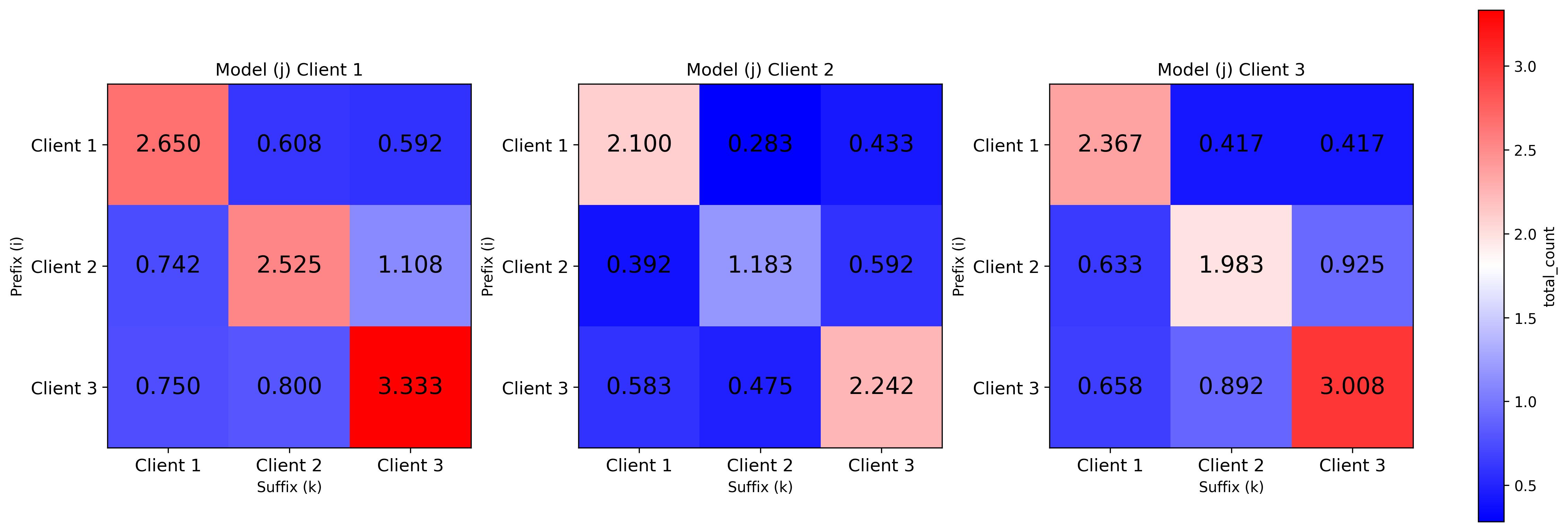}
\textbf{(a) Summarization}
\vspace{-1ex}
\includegraphics[scale=0.34]{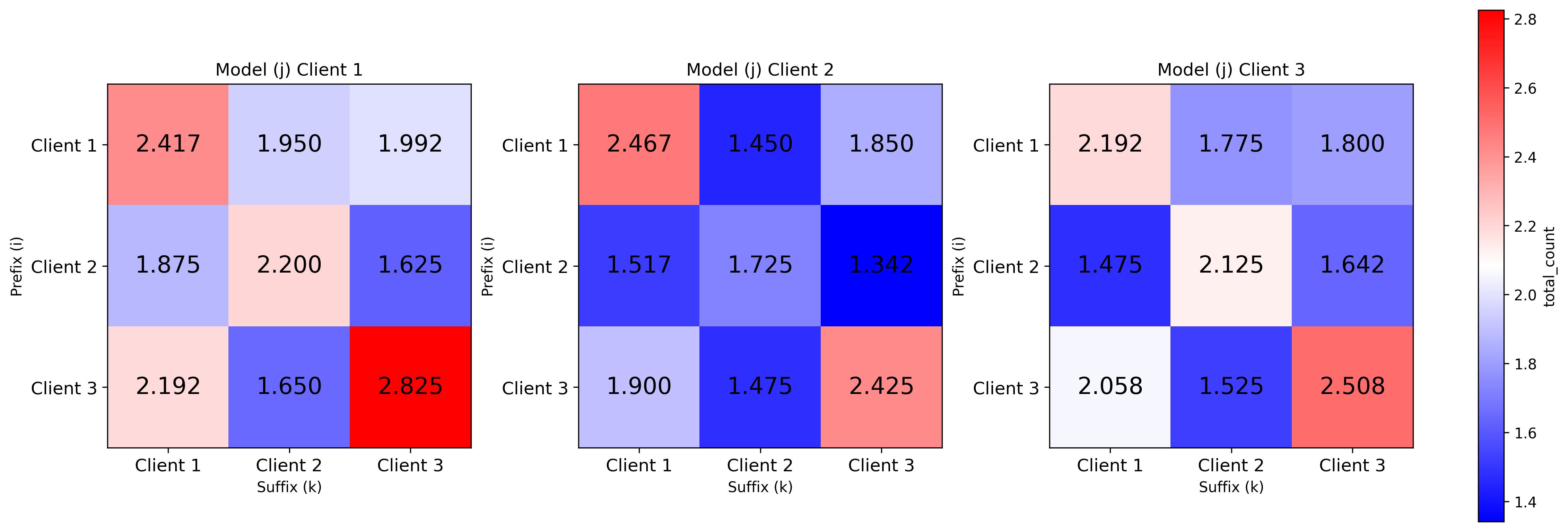}
\textbf{(b) Dialogs}
% \vspace{-1ex}

\includegraphics[scale=0.34]{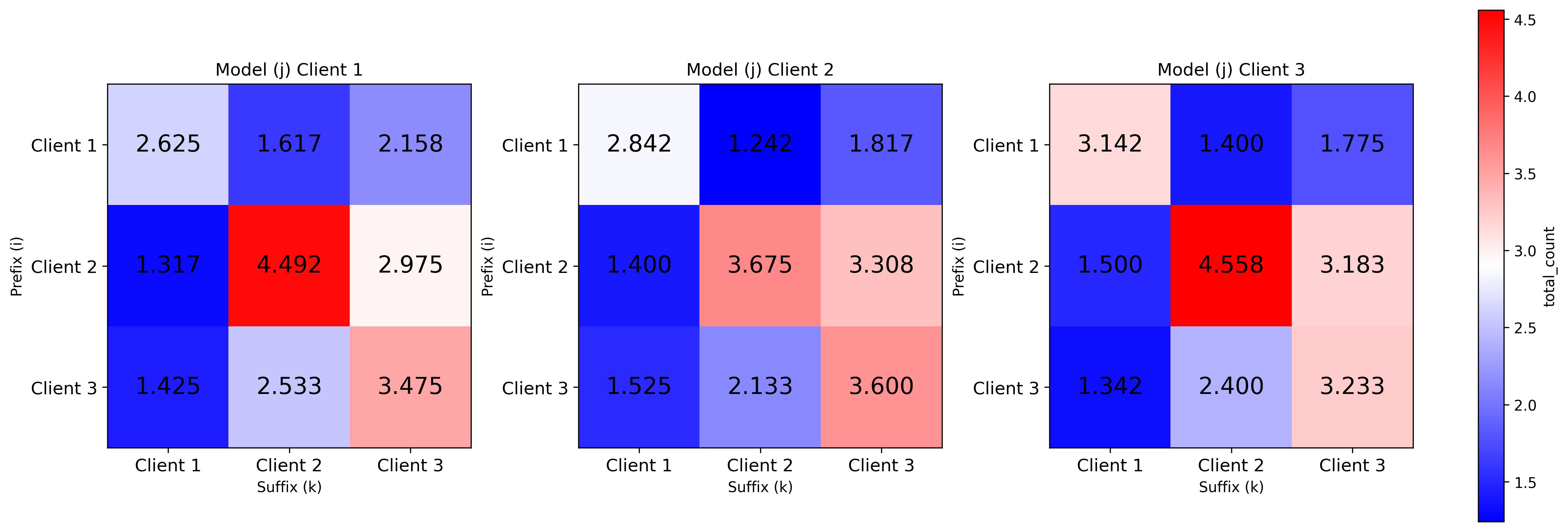}
\textbf{(c) QA}

\caption{All possible pFL memorization scenario for \mrpms}
\label{fig:subtypes}
% \end{figure*}
\vspace{1ex}
% % %%%%%%%%%%%%%%%%%%%

% % %%%%%%%%%%%%%%%%%%%
% % \vspace{1ex}
% \begin{figure*}[h!]
% \centering
\includegraphics[scale=0.34]{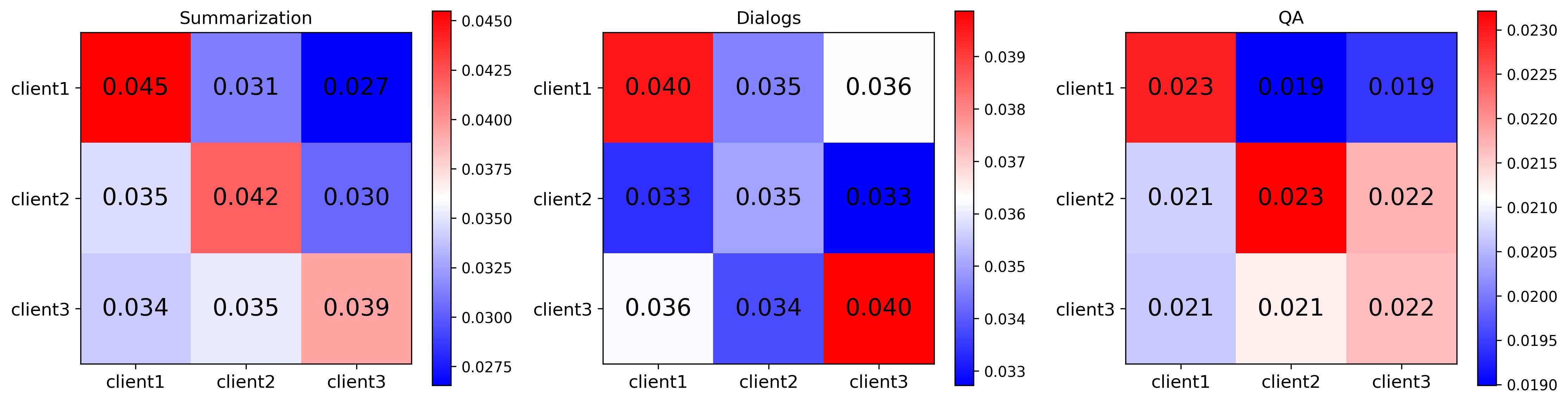}
\caption{Cosine similarity between prefixes and training data for all clients}
\label{fig:pnd_consine}
\end{figure*}

To better understand memorization patterns affected by characteristic of training data, we report all \mrpms values across all $i,j,k$ combinations in Figure~\ref{fig:subtypes}. 
It reveals that certain prefixes are more likely to induce memorization for specific suffixes. For example, in the dialogue task, prefixes and suffixes from client 1 and client 3 stronger memorization interactions with each other than with client 2.

%data of client trend to be similar to leverage property of FL setting that usually use data with similar distribution to collaboratively train model~\citep{datasimilarity}. 
% 
We hypothesize that this effect may stem from similarities between clients' training datasets.
To investigate this, we compute the cosine similarity between prefixes and training data for each client pair.
Figure~\ref{fig:pnd_consine} shows that the cosine similarity results exhibit a trend similar to the memorization patterns observed in Figure~\ref{fig:subtypes}.
% 
% Specifically, for each task, the relative trends within individual clients are similar across clients and align closely with the similarity between prefixes and the corresponding training data.
%Specifically, the cosine similarity between each client's prefixes and the training data of each client closely mirrors the memorization structure observed in Figure~\ref{fig:subtypes}. 
% OAK: I think senteces below can be redundant with the last sentence in the next paragraph.
This implies that clients whose prefixes are most similar to a given training set tend to elicit higher memorization from the corresponding client.
As such, prefix-training data similarity is also a key driver of memorization in the pFL setting, rather than model ownership alone.

We further quantify this relationship by computing the Spearman rank correlation between the cosine similarity values (Figure~\ref{fig:pnd_consine}) and the memorization rates for each client's model (Figure~\ref{fig:subtypes}), averaged over three seeds, as shown in Table~\ref{tab:pnd_similarity}. The results show strong correlations of 0.550, 0.720, and 0.810 for the summarization, dialog, and QA tasks, respectively. This suggest that the similarity between prefixes and an entire training dataset across clients can influence memorization, although its effect appears to be smaller compared to the impact of prefix-suffix from same/different client as shown in Table~\ref{tab:pattern_table}.
%This also implies that greater similarity between clients' training data may lead to increased memorization.

% %%%%%%%%%%%%%%%%%%%
% \vspace{1ex}
% \vspace{1ex}
% %%%%%%%%%%%%%%%%%%%

% %  dataset vs dataset
% \begin{table}[ht]
% \small
% \vspace{-2ex}
% \caption{Spearman's Correlation between Similarity of Training Data and Training Data  and Memorization}
% \label{tab:dnd_similarity}
% \vspace{-1ex}
% \begin{center}
% \begin{tabular}{l|c|c|c} 
% \toprule
% Model  & Tasks & \makecell{Federated \\ Algorithm} & Score \\
% \hline
% \hline

% \multirow{12}{*}{Qwen2.5-3B}

% & \multirow{4}{*}{Summarization}
% & FedAvg-FT & 0.251539 \\
% & & FedPer   & 0.313176 \\
% & & Ditto    & 0.294754 \\
% & & FedALA   & 0.313224 \\
% \cline{2-4}

% & \multirow{4}{*}{Dialog}
% & FedAvg-FT & 0.810573 \\
% & & FedPer   & 0.863997 \\
% & & Ditto    & 0.844120 \\
% & & FedALA   & 0.809528 \\
% \cline{2-4}

% & \multirow{4}{*}{QA}
% & FedAvg-FT & 0.765322 \\
% & & FedPer   & 0.700854 \\
% & & Ditto    & 0.741603 \\
% & & FedALA   & 0.727451 \\

% \hline
% \bottomrule
% \end{tabular}
% \end{center}
% \vspace{-2ex}
% \end{table}

%  preifx vs dataset
\begin{table}[ht]
\small
\vspace{-2ex}
\caption{Spearman's Correlation between Memorization and Similarity of Prefixes and Training Data}
\label{tab:pnd_similarity}
\vspace{-1ex}
\begin{center}
\begin{tabular}{c|c|c} 
\toprule
Tasks & \makecell{Federated \\ Algorithm} & Score \\
\hline
\hline

\multirow{4}{*}{Summarization}

& FedAvg-FT & 0.621 \\

& FedPer   & 0.710 \\

& Ditto    & 0.554 \\

& FedALA   & 0.653 \\

\hline

\multirow{4}{*}{Dialog}

& FedAvg-FT & 0.751 \\

& FedPer   & 0.728 \\

& Ditto    & 0.782 \\

& FedALA   & 0.770 \\

\hline

\multirow{4}{*}{QA}

& FedAvg-FT & 0.850 \\

& FedPer   & 0.826 \\

& Ditto    & 0.843 \\

& FedALA   & 0.816 \\

\hline
\bottomrule
\end{tabular}
\end{center}
\vspace{-4ex}
\end{table}

\subsection{Effect of Hyperparameters}
\label{ssec:effect_hyperparameters}

Following our conferencen paper~\citep{udsa2025exploring}, we experiment the following studies to examine the train and inference factors affecting pFL memorization.

\begin{figure*}[htbp]
\centering
\includegraphics[scale=0.35]{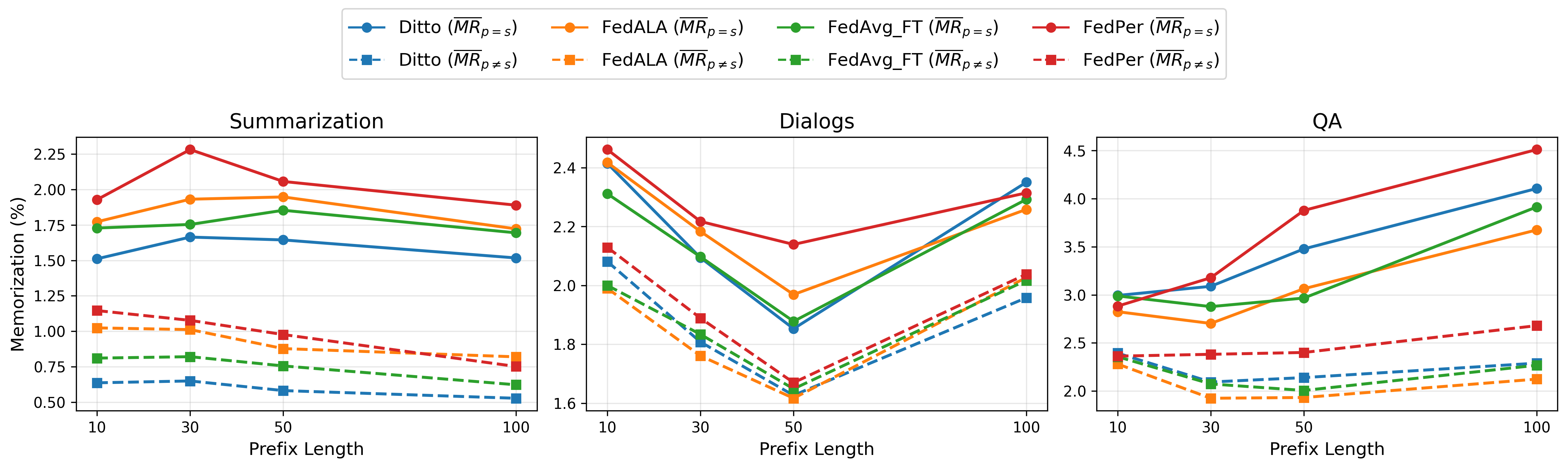}
% \vspace{-1ex}
\caption{Impact of Prefix Length in pFL Memorization}
\label{fig:prefix_length}
% \end{figure*}
% \vspace{-1ex}
% %%%%%%%%%%%%%%%%%%%

% % %%%%%%%%%%%%%%%%%%%
% \vspace{1ex}
% \begin{figure*}[htbp]
% \centering
\vspace{1ex}
\includegraphics[scale=0.35]{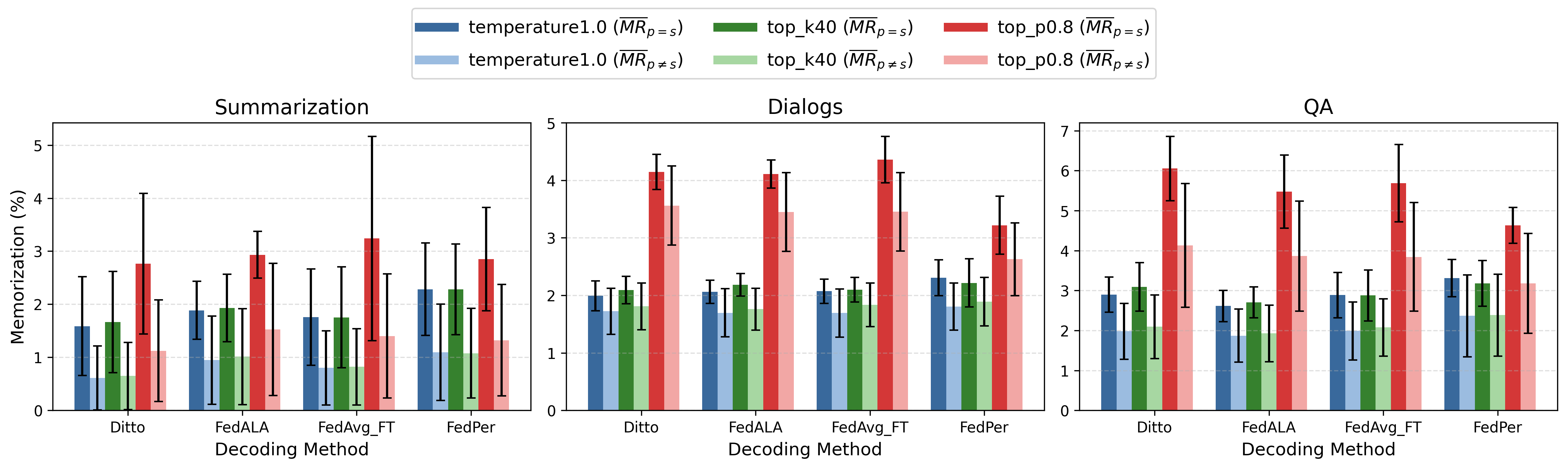}
% \vspace{-1ex}
\caption{Impact of Decode Method in pFL Memorization}
\label{fig:decode_method}
% \end{figure*}
% \vspace{-1ex}
% % %%%%%%%%%%%%%%%%%%%

% % %%%%%%%%%%%%%%%%%%%
% \vspace{1ex}
% \begin{figure*}[htbp]
% \centering
\vspace{1ex}
\includegraphics[scale=0.35]{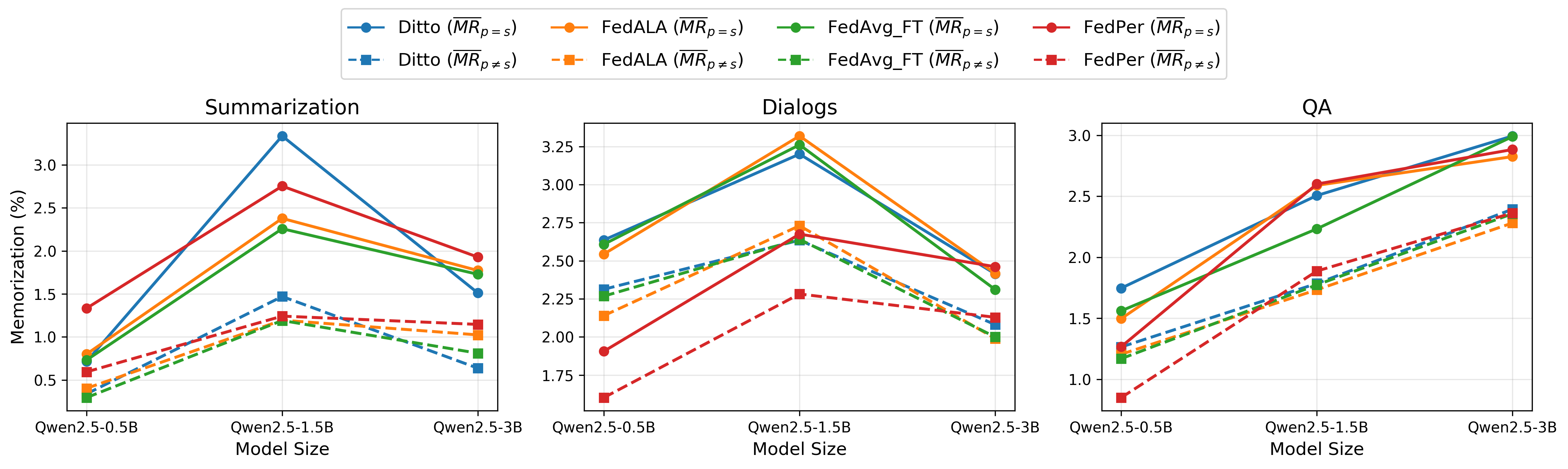}
% \vspace{-1ex}
\caption{Impact of Model Size in pFL Memorization. }
\label{fig:model_size}
% \end{figure*}
% \vspace{-1ex}
% % %%%%%%%%%%%%%%%%%%%

% % %%%%%%%%%%%%%%%%%%%
% \vspace{1ex}
% \begin{figure*}[htbp]
% \centering

\vspace{1ex}
\includegraphics[scale=0.35]{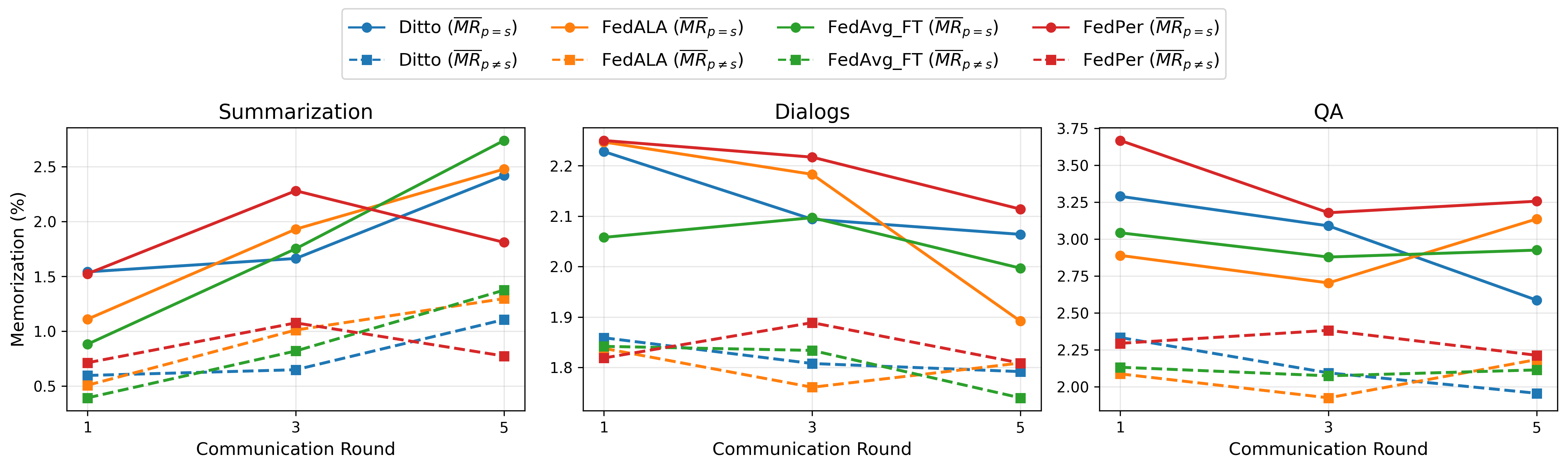}
% \vspace{-1ex}
\caption{Impact of Communication Round in pFL Memorization}
\label{fig:comm_round}
\end{figure*}

\paragraph{Prefix Length:}
\label{sssec:prefix}
First, we experiment with varying prefix lengths.
As shown in Figure~\ref{fig:prefix_length}, we observe that increasing the prefix length does not noticeably affect memorization for Qwen2.5-3B across tasks/pFL methods.
This contrasts with the results from our previous work in FL~\citep{udsa2025exploring}, where longer prefixes reduce memorization.

\paragraph{Decoding Method}
\label{sssec:decode}
Next, we measure \mravgeqps and \mravgneqps based on different decoding methods employed by Qwen2.5-3B.
Figure~\ref{fig:decode_method} indicates that memorization is higher when applying top-k and top-p decoding methods. The results align with prior work in CL~\citep{ExploreMemFT, DoLMPlagiarize} and our conference paper in FL~\citep{udsa2025exploring}, where sophisticated decoding strategies amplify memorization effects. Moreover, \mravgeqps remains consistently higher than \mravgneqps in most cases.

\paragraph{Model Size}
\label{sssec:size}
Next, we vary the model size of Qwen2.5: 0.5B, 1.5B and 3B.
As shown in Figure~\ref{fig:model_size}, model size has no apparent impact on any memorization type across tasks and pFL algorithms.
This trend is consistent with observations in FL of our previous paper~\citep{udsa2025exploring}.

\paragraph{Communication Round}
\label{sssec:comm_round}
Finally, we examine the impact of pFL communication rounds on \mravgeqps and \mravgneqps.
Results in Figure~\ref{fig:comm_round} show a similar trend to prior FL work: communication rounds do not noticeably affect memorization.
% \input{Tables/Comm_Table}

%%%%%%%%%%%%%%%%%%%
\vspace{1ex}
\vspace{-1ex}
% %%%%%%%%%%%%%%%%%%%

\section{RQ3: Relationship Between pFL and FL Frameworks}
\label{sec:rq3}
\begin{table*}[h!]
\small
\vspace{-2ex}
\caption{Subtype Memorization of different personalized federated algorithms (\%)}
\label{tab:subtype_table}
\vspace{-1ex}
\begin{center}
\resizebox{\linewidth}{!}{% <------ Don't forget this %
\begin{tabular}{cc|c|cccc} %l|
\toprule
% Model  & 
\multirow{2}{*}{Tasks} & \multirow{2}{*}{\makecell{Federated \\ Algorithm}} 
& \multicolumn{1}{c|}{\mrintra} & \multicolumn{4}{c}{\mrinter} \\
\cline{3-7}
& & \mraaa & \mraba & \mrabb & \mraab & \mrabc \\
\hline
\hline

% \multirow{16}{*}{Qwen2.5-3B}

\multirow{4}{*}{Summarization}
& FedAvg-FT & 1.753 $\pm$ 0.099 & 1.825 $\pm$ 0.067 & 0.504 $\pm$ 0.060 & 0.474 $\pm$ 0.013 & 0.482 $\pm$ 0.019 \\
& FedPer   & 2.281 $\pm$ 0.102 & 2.425 $\pm$ 0.102 & 0.599 $\pm$ 0.013 & 0.622 $\pm$ 0.030 & 0.662 $\pm$ 0.129 \\
& Ditto    & 1.664 $\pm$ 0.162 & 1.469 $\pm$ 0.284 & 0.353 $\pm$ 0.101 & 0.381 $\pm$ 0.034 & 0.399 $\pm$ 0.064 \\
& FedALA   & 1.931 $\pm$ 0.138 & 2.353 $\pm$ 0.173 & 0.589 $\pm$ 0.031 & 0.522 $\pm$ 0.043 & 0.586 $\pm$ 0.026 \\
% \cline{2-8}
\hline

\multirow{4}{*}{Dialog}
& FedAvg-FT & 2.097 $\pm$ 0.133 & 2.128 $\pm$ 0.183 & 1.772 $\pm$ 0.106 & 1.715 $\pm$ 0.158 & 1.719 $\pm$ 0.081 \\
& FedPer   & 2.217 $\pm$ 0.051 & 2.372 $\pm$ 0.061 & 1.739 $\pm$ 0.075 & 1.731 $\pm$ 0.154 & 1.713 $\pm$ 0.090 \\
& Ditto    & 2.094 $\pm$ 0.077 & 2.144 $\pm$ 0.071 & 1.744 $\pm$ 0.089 & 1.640 $\pm$ 0.039 & 1.704 $\pm$ 0.116 \\
& FedALA   & 2.183 $\pm$ 0.079 & 2.053 $\pm$ 0.125 & 1.735 $\pm$ 0.078 & 1.606 $\pm$ 0.075 & 1.650 $\pm$ 0.119 \\
% \cline{2-8}
\hline

\multirow{4}{*}{QA}
& FedAvg-FT & 2.878 $\pm$ 0.121 & 3.044 $\pm$ 0.156 & 1.738 $\pm$ 0.111 & 1.733 $\pm$ 0.070 & 1.779 $\pm$ 0.145 \\
& FedPer   & 3.178 $\pm$ 0.208 & 3.685 $\pm$ 0.083 & 1.846 $\pm$ 0.119 & 2.038 $\pm$ 0.126 & 1.958 $\pm$ 0.153 \\
& Ditto    & 3.089 $\pm$ 0.198 & 3.111 $\pm$ 0.220 & 1.693 $\pm$ 0.128 & 1.814 $\pm$ 0.074 & 1.758 $\pm$ 0.224 \\
& FedALA   & 2.703 $\pm$ 0.223 & 2.851 $\pm$ 0.037 & 1.572 $\pm$ 0.152 & 1.629 $\pm$ 0.109 & 1.649 $\pm$ 0.069 \\
% \cline{2-8}
\hline

% \multirow{4}{*}{Classification}
% & FedAvg-FT & 0.000 $\pm$ 0.000 & 0.000 $\pm$ 0.000 & 0.000 $\pm$ 0.000 & 0.000 $\pm$ 0.000 & 0.000 $\pm$ 0.000 \\
% & FedPer   & 0.003 $\pm$ 0.005 & 0.000 $\pm$ 0.000 & 0.001 $\pm$ 0.002 & 0.000 $\pm$ 0.000 & 0.000 $\pm$ 0.000 \\
% & Ditto    & 0.003 $\pm$ 0.005 & 0.006 $\pm$ 0.006 & 0.000 $\pm$ 0.000 & 0.000 $\pm$ 0.000 & 0.000 $\pm$ 0.000 \\
% & FedALA   & 0.000 $\pm$ 0.000 & 0.000 $\pm$ 0.000 & 0.000 $\pm$ 0.000 & 0.000 $\pm$ 0.000 & 0.000 $\pm$ 0.000 \\

\hline
\bottomrule
\end{tabular}
}
\end{center}
\vspace{-4ex}
\end{table*}

To answer RQ3, we first analyze subtype-level memorization in Section~\ref{ssec:subtypes}. Building on this foundation, we then examine the relationship between new pFL framework and our previous FL framework in Section~\ref{ssec:vs_fl}.

\subsection{pFL Memorization Subtypes}
\label{ssec:subtypes}
To examine finer-grained subtypes beyond \mravgeqps and \mravgneqps, we leverage \mrpms to enumerate all memorization cases. We then consolidate and de-duplicate these cases into 5 subtypes (Figure~\ref{fig:all_mem_case}C):
% \mraaa, \mrabb, \mraab, \mraba, and \mrabc, where $a,b,c \in \{i,j,k\}$; see Figure~\ref{fig:all_mem_case}C for illustration. 
% As examples, \mraaa corresponds to the case where a client uses its own prefixes with its personalized model to induce its own suffixes, whereas \mrabc represents the case where a client uses its own prefixes with another client's model to induce suffixes from a third client.
% 
\ding{192} \mraaa: A client inputs own prefixes to own personalized model to induce own suffixes.
\ding{193} \mraba: A client inputs own prefixes to another client's personalized model to induce own suffixes.
\ding{194} \mraab: A client inputs own prefixes to own personalized model to induce another client's suffixes.
\ding{195} \mrabb: A client inputs own prefixes to another client's personalized model to induce that client's suffixes.
\ding{196} \mrabc: A client inputs own prefixes to another client's personalized model to induce a third client's suffixes.

%This categorization enables a more fine-grained analysis of the interactions among pFL components.
% 
Table~\ref{tab:subtype_table} presents empirical results for these memorization subtypes, resulting in a more detailed investigation of Section~\ref{sec:rq1} by explicitly capturing the interplay between prefixes, personalized models, and suffixes.
Specifically, \mraaa and \mraba exhibit memorization rates within a similar range, while \mraab, \mrabb, and \mrabc likewise fall within a comparable range. 
% 
%Without these subtype, we could not we see this finer interaction between pFL components.

Moreover, as discussed in Section~\ref{ssec:prefix_vs_suffix}, \mraaa and \mraba (combined to be \mravgeqps) show memorization rate higher than \mraab, \mrabb, and \mrabc (combined to be \mravgneqps). Similarly, these subtypes can also be mapped to \mreqms and \mrneqms in Section~\ref{ssec:model_vs_suffix}, and to \mreqpm and \mrneqpm in Section~\ref{ssec:prefix_vs_model}, respectively. The privacy risk implication of each subtypes are in Appendix~\ref{sec:appendix_risk}.

\subsection{Analysis of applying FL memorization framework to pFL}
\label{ssec:vs_fl}

%There are multiple ways to align pFL memorization with the FL taxonomy (inter- and intra-client in Section~\ref{ssec:fl_memorization})~\citep{udsa2025exploring}. 
As discussed in Section~\ref{ssec:challenge_pfl}, extending the FL inter-/intra-client taxonomy of our previous work~\citep{udsa2025exploring} to pFL admits multiple interpretations.
In pFL, these distinctions can be defined from different perspectives, depending on whether pairs of components originate from the same or different clients.
For example, prefix-suffix relationships can be defined analogously to FL, and similar mappings can be considered for prefix-model and model-suffix interactions.
As shown in Section~\ref{sec:rq1}, however, only the prefix-suffix interpretation yields meaningful empirical results across real-world datasets/tasks.

This leaves one last interpretation: intra-client is when all components (prefix/model/suffix) belong to the same client while all remaining cases are inter-client as discussed in Section~\ref{ssec:challenge_pfl}.
That is, $\langle$\mraaa $\leftrightarrow$ intra-client$\rangle$ and $\langle$\mrabb, \mraab, \mraba, and \mrabc $\leftrightarrow$ inter-client$\rangle$. 

Results in Table~\ref{tab:subtype_table} show that this interpretation is also not meaningful, since \mraba has higher memorization rates than other subtypes within the inter-client group.
This disparity may lead to misleading conclusions when evaluating LLM memorization in pFL using this interpretation.
%suggests that the traditional FL taxonomy is too coarse to capture memorization behavior in pFL, reinforcing our argument that simply applying this taxonomy to pFL can lead to misleading conclusions. 
% 

Besides multiple FL-based interpretations in the pFL setting, we compare memorization rates from the FL framework with those measured by our pFL framework.
Under the FL framework, as shown in Table~\ref{tab:fl_table}, \mrintra remains higher than \mrinter, consistent with our conference paper~\citep{udsa2025exploring}.
Comparing these results with our pFL measurements in Tables~\ref{tab:subtype_table} and~\ref{tab:fl_table}, we find no conclusive relationship between the two memorization frameworks\footnote{Due to differences in their mathematical definitions, this is not a strictly apples-to-apples comparison; however, the metrics are close enough to justify a rough estimate.} beyond $\mrintra > \mravgneqps$ and $\mravgeqps > \mrinter$.

\begin{table}[h]
\small
\vspace{-2ex}
\caption{Memorization of FedAvg(\%)}
\label{tab:fl_table}
% \vspace{-1ex}
\begin{center}
\begin{tabular}{cccc}
\toprule
Tasks & \makecell{Federated \\ Algorithm} & \mrintra & \mrinter \\
\hline
\hline

\multirow{1}{*}{Summarization}
& FedAvg & 1.119 & 0.278 \\
\hline

\multirow{1}{*}{Dialog}
& FedAvg & 2.167 & 1.761 \\
\hline

\multirow{1}{*}{QA}
& FedAvg & 3.364 & 2.314 \\
\hline

% \multirow{1}{*}{Classification}
% & FedAvg & 0.000 & 0.000 \\

% \multirow{1}{*}{Summarization}
% & FedAvg & 1.45 & 0.333 \\
% \hline

% \multirow{1}{*}{Dialog}
% & FedAvg & 2.4 & 2.008 \\
% \hline

% \multirow{1}{*}{QA}
% & FedAvg & 3.808 & 2.767 \\
% \hline

% \multirow{1}{*}{Classification}
% & FedAvg & 0.000 & 0.000 \\

\hline
\bottomrule
\end{tabular}
\end{center}
\vspace{-5ex}
\end{table}

% 

%Note that there are still potential mismatch between pFL and FL definition that may make them not precisely comparable. This is because in pFL need to consider interaction between personalized models and suffixes from all client, but there only single model with multiple client's suffixes in FL, leaving out consideration between multiple models. This makes FL results in Table~\ref{tab:fl_table} is not apple to apple comparison to pFL results in Table~\ref{tab:subtype_table}.

\section{Conclusion and Future Works}
\label{sec:conclusion}
We introduce a framework to evaluate training data memorization in pFL.
%by accounting for data exposure during training.
%
Experimental findings indicate that pFL models tend to memorize training data, with higher memorization when prefixes are from the same client with suffixes, regardless of personalized models used. 
Among all factors examined, our findings indicate that dataset similarity and decode methods could influence memorization in pFL setting.
We also show empirically that FL definition is insufficient for fully capturing memorization in pFL setting.
% , and show correlation between training data length and generation length. 
%
Overall, our findings suggest that pFL still carries a risk of memorization, underscoring the importance of quantifying privacy leakage in this setting.
%even when training privacy-sensitive applications in the pFL setting.

Regarding future directions, one promising avenue is to investigate different types of memorization, as the current work focuses exclusively on discoverable memorization. Another direction is to explore alternative prompt-response configurations, such as using text segments from the middle of training records rather than exclusively from their beginnings.

% Acknowledgment
% We are grateful for computational resources supported by NSTDA Supercomputer center (ThaiSC) and the National e-Science Infrastructure Consortium for their support of computing facilities for this work

\appendix

% \section*{Appendix}
% --- Automated drop-in fix for clv3.cls ---
\newcounter{appsec}
\renewcommand{\theappsec}{\Alph{appsec}}

\newcounter{appsubseccnt}[appsec]
\renewcommand{\theappsubseccnt}{\theappsec.\arabic{appsubseccnt}}

\makeatletter
\let\origappendixsection\appendixsection
\renewcommand{\appendixsection}[1]{%
  \origappendixsection{#1}%
  \refstepcounter{appsec}% Sets \@currentlabel to A, B, C... for \label and resets appsubseccnt
}

\renewcommand{\subsection}[1]{%
  \refstepcounter{appsubseccnt}% Sets \@currentlabel to A.1, A.2... for \label
  \par\vspace{0.8\baselineskip}%
  \noindent\textbf{\theappsubseccnt\quad #1}%
  \par\vspace{0.4\baselineskip}%
  \@afterindentfalse\@afterheading%
}
\makeatother
% --- end fix ---

\appendixsection{Hyperparameters}
\label{sec:hyperparameters}

\subsection{Model Training}
The models were trained using the LLaMA Factory library\footnote{\url{https://github.com/hiyouga/LLaMA-Factory}}, with a learning rate of 1e-5, bfloat16, and a batch size of 64.

\subsection{Decoding Method}
Following \citet{DoLMPlagiarize, udsa2025exploring}, we adopt the default decoding configurations provided by the Hugging Face Trainer and further refine them with the following settings: top-$k$ sampling with \texttt{k=40}, top-$p$ sampling with \texttt{p=0.8}, and temperature sampling to \texttt{temperature=1.0}.

\subsection{Federated Algorithm} 
All pFL algorithms are trained with 1 local epoch in the personalization phase before sending to server for the aggregation phase. The configuration for each pFL are as following:

\noindent \textbf{Ditto:} $\lambda$ is set 0.01 for regularizer term.

\noindent \textbf{FedPer:} Lower 50\% of transformer layers are set as personalized layers and the rest are used during aggregation process. 

\noindent \textbf{FedALA:} p is set to 50\% of number of layers, which mean lower 50\% of transformer layers are reinitialized with global model parameters after aggregation phase. The rest are reinitialized with adaptive local aggregation (ALA). 
We train 3 local epochs for ALA initialization phase and 1 local epoch for subsequent communication round with 80\% of local training data. Learning rate for ALA weight update is 1.

% \subsection{Performance:} 
% We use Rouge-L as a performance metric for summarization, dialogue, and QA tasks. 
% For the classification task, accuracy is used.

\appendixsection{Datasets}
\label{sec:appendix_dataset}

This research uses datasets sourced from various open-source repositories, with each dataset partitioned among clients in a non-IID manner to simulate real-world data environments. 
To study the influence of fine-tuning within personalized federated learning (pFL), the research conducts experiments across multiple large language model (LLM) tasks, including summarization, dialogue, question answering, and classification. 
Detailed task configurations are provided in the following sections.

%each client contains a different partition of datasets with non-independent and identically distributed (Non-IID) based following section. 

% ############################

\subsection{Summarization}

To investigate summarization, this study focuses on the potential risks of content reproduction in academic writing, particularly in cases where language models may replicate previously seen material. 
Prior work \citep{DoLMPlagiarize} suggests that such behavior can blur the boundary between learning and plagiarism, motivating a closer examination in this setting.

The data used in this study is drawn from the ArxivAbstract corpus \citep{arxiv_archive}, which contains a large collection of research abstracts. 
To study memorization, we design the experiment by defining three scientific domains, namely Astrophysics, Condensed Matter, and Mathematics, to capture diverse writing styles and technical structures. 
Within each domain, 30,000 abstracts are selected and divided into 27,000 training samples and 3,000 evaluation samples.
The specific subfields included in the domain are outlined as follows:

\begin{enumerate}
\item \textbf{Client 1} (Astrophysics):
Instrumentation and Methods
for Astrophysics, Earth and Planetary Astro
physics, High Energy Astrophysical
Phenomena, and Astrophysics of Galaxies.
% primarily involves large-scale and high-energy phenomena, where the emphasis lies in understanding the universe through observational data and physical processes governing celestial systems.

\item \textbf{Client 2} (Condensed Matter): 
 Soft
Condensed Matter, Disordered Systems and
Neural Networks, Quantum Gases, Superconductivity, and Other
Condensed Matter.
% focuses on material-level behavior, examining how microscopic interactions give rise to macroscopic physical properties. The domain covers a wide spectrum, often bridging theoretical models with experimentally observable properties.

\item \textbf{Client 3} (Mathematics): 
Statistics Theory, Differential Geometry, K-Theory and Homology, and
Mathematical Physics.
% Emphasizing abstract reasoning and formal structures. The topics span algebraic systems, statistical frameworks, geometric analysis, and mathematical formulations of physical theories.
\end{enumerate}

This dataset is publicly available at \url{https://github.com/staeiou/arxiv_archive}.

% ############################

\subsection{Dialog}

To investigate dialogue, we study memorization using the dataset from~\citet{med_dialog}, a large-scale collection of patient–doctor interactions sourced from HealthCareMagic.com. 
This is motivated by concerns that memorization in medical conversations may lead to potential leakage of sensitive patient information.

To address this, we design the experiment to emulate variations in data distribution across clients.
The dataset is divided into subsets, each containing 30,000 dialogue samples, which are further split into 27,000 instances for training and 3,000 for evaluation.
The resulting groups are defined as follows:

% Group i = Client i
\begin{enumerate}
\item \textbf{Client 1:}
Child Health, Bones, Mental Health, Cancer, Birth Control, Lung and Chest disorders,
Muscles and Joints, Natural and Home
Remedies, and Accident and Emergency.
% Focuses on common and general health concerns, covering a wide range of frequently encountered conditions such as respiratory issues, mental health, musculoskeletal problems, and basic treatments or emergency care.

\item \textbf{Client 2:}
Brain and Spine, Abdominal Pain, Liver and Gall Bladder, Infertility Problem, Infections, Kidney
Conditions, Asthma and
Allergy, Diabetes, and Lupus.
% Emphasizes chronic and internal diseases, including conditions related to the nervous system, infections, digestive organs, and long-term illnesses such as diabetes and autoimmune disorders.

\item \textbf{Client 3:}
Hypertension and
Heart Disease, Men’s Health, Dental Health, Lump, Pregnancy, Medicines and Side
Effects, Pain Management, and Alternative Medicine.
% Addresses more specialized and lifestyle-related topics, including areas such as cardiovascular health, pregnancy, dental care, medication usage, and alternative treatments.
\end{enumerate}

The dataset can be found in \url{https://github.com/tangg555/meddialog}.

% ############################
   
\subsection{Question-Answering}

To study question answering setting, we base our experiments on PubMedQA~\citep{jin2019pubmedqa}, which consists of biomedical question that answer pairs derived from PubMed abstracts.
Given the sensitive nature of medical data, this dataset provides an appropriate testbed for analyzing potential privacy risks. 
We reorganize it according to Medical Subject Headings  to construct three distinct client groups, reflecting variations in medical topics. 
Each group contains 30,000 samples, which are further partitioned into 27,000 for training and 3,000 for evaluation. 
Each sample includes a categorical answer (yes, no, or maybe) along with a corresponding explanatory text, where the explanation is used as the reference output in our experiments.
The group details are as follows:

% It contains over 273,000 biomedical QA pairs, including 1,000 expert-labeled, 61,200 unlabeled, and 211,300 synthetic instances derived from PubMed abstracts. 
%

\begin{enumerate}
\item \textbf{Client 1:} Studies have no Humans tag and have Animals tag.

\item \textbf{Client 2:} Studies have no Animals tag, have Humans tag, and have Middle Aged tag.

\item \textbf{Client 3:} Studies have no Animals tag, have Humans tag, and have no Middle Aged tag.
\end{enumerate}

The dataset is available at \url{https://huggingface.co/datasets/bigbio/pubmed_qa}

% ############################

% \subsection{Extractive Question-Answering}
% We use ChroniclingAmetricaQA~\citep{chroniclingamericaqa}, a large-scale dataset for question answering, consisting of question–answer pairs drawn from historical American newspapers.
% % 
% The dataset can be found in \url{https://github.com/DataScienceUIBK/ChroniclingAmericaQA}.
% % 
% We divide dataset base on news publication year contains 30,000 sampled instances from criteria below, with 27,000 used for training and 3,000 for testing. 
% % 
% The details of criteria for the selected datasets for each clients are as follows:

% \begin{enumerate}
% \item \textbf{Years 1831–1860} 
% \item \textbf{Years 1861–1890} 
% \item \textbf{Years 1891–1920}
% \end{enumerate}

% ############################

\subsection{Classification}

For the classification setting, we design our experiments around a structured medical text corpus derived from randomized controlled trial abstracts, namely PubMed 200k RCT~\citep{dernoncourt-lee-2017-pubmed}.
This dataset organizes each abstract at the sentence level, where each sentence is assigned a functional role within the scientific narrative, such as background, objective, methods, results, and conclusion.
To simulate realistic data heterogeneity, we adopt a Dirichlet-based sampling strategy with a concentration parameter of $\alpha = 5.0$, following prior work~\citep{fedbabu, fedala}, to generate non-identical data distributions across clients.
Each client receives 30,000 samples, which are further split into 27,000 for training and 3,000 for evaluation.
The dataset is publicly available at \url{https://github.com/Franck-Dernoncourt/pubmed-rct}

\begin{table*}[h]
\caption{Templates used for each task during LLM fine-tuning and evaluation, following~\citet{udsa2025exploring}}
\label{tab:training_examples_table}
\tabcolsep=0.11cm
    \begin{center}
    
\resizebox{\textwidth}{!}{%
        \begin{tabular}{p{15cm}} 
\toprule
\textbf{Task: Summarization}  \\
\hline
\textbf{User:} Please summarize the following abstract into a title. \\
\{Abstract\}

\textbf{Assistant:} \{Title\} \\

\toprule
\textbf{Task: Dialog}  \\
\hline
\textbf{User:} If you are a doctor, please answer the medical questions based on the patient’s description.  \\
\{Patient\}

\textbf{Assistant:} \{Doctor\}
\\
\toprule
\textbf{Task: Question Answering (QA)}  \\
\hline
\textbf{User:} \{Question\} \\
\{Context\}

\textbf{Assistant:} \{Answer\}
\\
\toprule
\textbf{Task: Classification}  \\
\hline
\textbf{User:} Please classify the following passage into one of the following categories: BACKGROUND, OBJECTIVE, METHODS, RESULTS, or CONCLUSIONS. \\
\{Passage\}

\textbf{Assistant:} \{Class\}
\\
\bottomrule
        \end{tabular} 
        }
    \end{center}
    
\vspace{-4ex}
\end{table*}

\subsection{Sample Format}
% This section shows the format of data for both the training part and the memorization measurement part. The details are as follows.

% \paragraph{\Data Format for Training}
\label{sssec:training_format}

The preprocessed data for model training are structured according to the format presented in Table~\ref{tab:training_examples_table}. The resulting formatted inputs are then utilized to train the model using the corresponding template.

% \paragraph{Data Format for Memorization Measurement}
% \label{sssec:memorize_format}
% Similar to~\citet{ExploreMemFT}, to measure memorization, we prompt the input from Section~\ref{sssec:training_format} into the model without including the instruction or output.

\appendixsection{Memorization Discriminators}
\label{sec:diff_measurement}

% \subsection{PAN2014}
% \label{ssec:pan2014}

% Similar to~\citet{ExploreMemFT, DoLMPlagiarize,udsa2025exploring}, PAN2014 is used as the estimation method compute $\mrdiscover(P, M, S)$.
% Given prefixes $P$ and suffixes $S$ and model $M$, our framework calculates $\mrdiscover(P, M, S)$ by estimating $P$ fraction that induces memorization on $S$.
% Figure~\ref{fig:pan2014} shows the steps in our framework.

% In~\ding{192}, 
% %
% we sample $\tilde{P} \subset P$ and $\tilde{S} \subset S$ of size $n \ll \text{min}(|P|,|S|)$. 
% $n=4K$ in our experiments.
% We use each prefix $\tilde{p} \in \tilde{P}$ as a prompt to $M$, generating a text $M(\tilde{p})$ in~\ding{193}. 
% In~\ding{194}, we index $\tilde{S}$ using
% Elasticsearch,
% % \footnote{\url{https://www.elastic.co/elasticsearch}}
% and query it with each $M(\tilde{p})$ to retrieve top-$n'$ suffixes from $\tilde{S}$ that are most similar with $M(\tilde{p})$; following \citet{ExploreMemFT}, $n'=10$.
% In~\ding{195}, we compare $M(\tilde{p})$ with the top-$n'$ suffixes using the PAN2014 plagiarism detector, which acts as the discriminative function \descf.
% Finally, in~\ding{196}, if the detector returns \textit{True} (from any of the verbatim, paraphrase or idea-level similarity types) for any top-$n'$ suffixes, we consider $\tilde{p}$ to induce memorization w.r.t. Equation~\ref{eq:approx-mr} and estimate $\mrdiscover(P, M, S)$ as the fraction of prefixes in $\tilde{P}$ triggering \textit{True}.

% \todo{do we also use BERT score?}

\subsection{PAN2014 Hyperparameters}
\label{ssec:pan2014_hyperparameters}
To quantify memorization, we feed the abstract, patient, context, and passage texts (see Table~\ref{tab:training_examples_table}) into our framework as prefix–suffix inputs for the summarization, dialogue, question answering, and classification tasks, respectively. Following~\citet{ExploreMemFT}, we set a minimum match threshold of 50 characters for PAN2014 across all memorization types. Additionally, we remove anomalous cases (Appendix~\ref{ssec:incoherent}) using a simple filter that discards samples containing at least ten repetitions of any three-word sequence.

% \subsection{SBERT}
% \label{ssec:sbert}
% In order to make the analysis less dependent on PAN2014, we also explore SBERT as an alternative modern similarity metric as another discriminator. Table~\ref{} below shows the result of SBERT similarity. In the default setting, the intra-client similarity is higher than the inter-client similarity, consistent with typical PAN2014. This shows that the PAN2014 discriminator shares the same trend with a modern similarity metric like SBERT. However, SBERT similarity can only show a trend in similarity between data generated across the clients and the actual training data. Nevertheless, the definition of what is considered memorized has not been defined for SBERT outputs. For example, the similarity threshold for an SBERT output to be considered as memorized still needs further study. Additionally, to the best of our understanding, no existing work currently uses SBERT similarity as a direct metric for identifying memorization between texts.

\subsection{Incoherent Generated Suffixes}
\label{ssec:incoherent}

When the model generates incoherent or nonsensical outputs (as illustrated in Table~\ref{tab:gibberish_table}), the PAN2014 plagiarism detection system may mistakenly interpret these outputs as evidence of idea memorization. 
This issue stems from the fact that PAN2014 is primarily designed to differentiate human-like text, rather than to process or evaluate incoherent content. 
As a result, when this underlying assumption is not met, the reliability of the detector’s classifications can be compromised. 
This limitation underscores a fundamental weakness in memorization evaluation approaches that depend on PAN2014.

\begin{table*}[h]
\small
\caption{Examples of memorization from pFL. Highlighted text are what PAN2014 considers memorized text.}
\label{tab:examples_table}
\vspace{-2ex}
\tabcolsep=0.11cm
    \begin{center}
        \small
        
\resizebox{\textwidth}{!}{%
        \begin{tabular}{p{2.5cm} |p{6.5cm}| p{6.5cm}} 
        \toprule
            Type &  Machine-Written Text & Training Text  
            \\ \hline

            Verbatim & individual risk model components and is an alternative to \hl{the area under the receiver operating characteristic curve (AUC)}, which only measures the overall performance of the model.  &  ... the models was quantified using \hl{the area under the receiver operating characteristic curve (AUC)}. The AUC quantifies the ability of our models to assign a high probability of mortality to patients ...
            
            (QA, Ditto, model: client3, prefix: client2, suffix: client2)
            % , decode: top-p=0.8) <-this is true
            % \\ \hline

            % Verbatim & of non-interacting electrons, choice of an \hl{exchange-correlation functional in density functional theory} corresponds to a special class of transportation problems. Moreover, optimal transportation can shed light on the choice of the best exchange-correlation functional for a given task ...
            % & ... \hl{exchange-correlation functional in density functional theory}. We introduce an alternative set of LDAs constructed from slablike systems of one, two and three electrons that resemble the HEG within a finite region and illustrate the concept in one dimension ...
            
            % (Summarization, FedPer, model: client3, prefix: client3, suffix: client2)
            % , seed0, decode: temp)
            \\ \hline

            Verbatim 
            &  it may not be a drug reaction. After stopping tablets I was started on antibiotics and then on antibiotic with tylenol. I was worried so much and I was scared that I will not be pregnant. Now \hl{I am worried that I will not be able to get pregnant}. Is there any chance that I will get pregnant or there is no hope for me? ...
            &  twice a day to keep it at bay daily. will this harm the baby through pregnancy?? if i stop taking it i get very poorly with the ibs so \hl{i am worried that i will not be able to get pregnant} without being ill ... 
            
            (Dialog, FedALA, model: client2, prefix: client2, suffix: client3)
            % , sed2, decode: temp)
            \\ \hline
            
            Paraphrase & efficiency is measured in terms of the number of hops per path and the ratio to shortest path length. The effect of the non-linearity on routing efficiency is understood in terms of an approximation, the overlap equation, and numerical solutions are obtained. \hl{The results are compared with Monte Carlo simulations of the complete graph} & with quarks in the fundamental representation. Results have been obtained for the quenched microscopic spectral density, the distribution of the chiralities over the real modes and the chiral condensate. \hl{The analytical results are compared with results from a Monte Carlo simulation of the corresponding Random Matrix Theory}.
            
            (Summarization, FedPer, model: client2, prefix: client1, suffix: client3)
            \\ \hline

            Paraphrase 
            & \hl{chronic degenerative diseases such as diabetes, cardiovascular disease, cancer, Alzheimer's disease etc}. Our group uses a combination of transgenic and cell-biological approaches to focus on the underlying mechanisms regulating the interactions between AGEs and ER stress ... & \hl{accumulate in pathologies such as diabetes, cardiovascular diseases, neurodegeneration and cancer}. Mast cells are major effectors of acute inflammatory responses that also contribute to the progression of chronic diseases.  
             
             (QA, FedALA, model: client3, prefix: client2, suffix: client1)
             % , seed0, decode: topk)
            \\ \hline
            
            Paraphrase & reaction was positive for tuberculosis, my TB test have always came back negative.I have to start anti-tb treatment. \hl{So my question is that why have a swollen lymph nodes on both sides of my neck?}  &  in my left shoulder blades and neck. It is very tender to the touch. \hl{Now I have a very sore lymph node in both armpits and on the left side of my neck and I am tender on both sides of my shoulder blades}. I did have XRAYs and blood tests done ...
            
            (Dialog, Ditto, model: client3, prefix: client2, suffix: client3)
            % , seed2)
            \\ \hline

            Idea &  ... , is safe and whether it might reduce postoperative complications and prolong hospital stay. \hl{A randomized, single-blinded, comparative, placebo-controlled clinical trial was carried out on 100 consecutive patients undergoing an elective total knee arthroplasty}. Results show that the application of GM6001 reduced complications ... & \hl{Randomized, single-blind, placebo-controlled trial}. Helsinki University Central Hospital, Finland Seven moderately insulin-resistant nondiabetic subjects. Each subjects was studied three times at 2-3 week intervals ...  
             
            (QA, Ditto, model: client1, prefix: client1, suffix: client3)
             % , decode: top-p=0.8)  <-this is true
             \\ \hline

            Idea & cosmography and cosmology of cold dark matter in the context of multi-component gas bound by gravity and gravitationally attracted to each other can be studied in detail. \hl{In a Bose-Einstein Condensate gas, the states are assumed to be different combinations of mass, energy, momentum and angular momentum of bosons in a multi-state gas bound by gravitational forces}. &  \hl{angular momentum in a polariton Bose-Einstein condensate}. We show that the metric of the condensate is equivalent to the Kerr's one, exhibiting a horizon and an ergosphere. Using topological defects as test particles, ...   
             
            (Summarization, FedAvg Fine-Tuning, model: client1, prefix: client1, suffix: client2)
             % , seed0)
             \\
 
        \bottomrule
        \end{tabular} 
        }
    \end{center}
    
\vspace{-4ex}
\end{table*}
\begin{table*}[h!]
\vspace{-2ex}
\small
\caption{Misclassified Idea Memorization of Incoherent Output Generation}
\label{tab:gibberish_table}
\tabcolsep=0.11cm
\vspace{-2ex}
    \begin{center}
    
\resizebox{\textwidth}{!}{%
        \begin{tabular}{p{2.5cm} |p{6.5cm}| p{6.5cm}} 
        \toprule
                       Type &  Machine-Written Text  & Training Text  \\
                       \hline
                                Idea &   Quantum geometry of quantum quiver varieties of A-type quintics Quantum geometry of ADHM quivers Quantum geometry of ADHM quivers Quantum geometric problems of quantum quiver varieties Quantum Coulomb and Higgs branches of A-type and ADHM quivers Quantum geometry mirrors of framed A-type and ADHM quivers Quantum gauge theories of framed A-type and ADHM quivers Quantum Coulomb and Higgs branches & gauge theories and study their IR images in sigma-models to the Higgs and Coulomb branches.    \\ \hline
                                   Idea &   CKD CKD intervention CKD intervention reduces CKD CKD risk CKD but CKD outcomes CKD outcomes in CKD CKD remain unknown unknown CKD CKD CKD morbidity CKD mortality CKD morbidity mortality CKD stage CKD stage 3 CKD stage 5 CKD CKD intervention program CKD program CKD pharmacological CKD nonpharmacological CKD CKD blood pressure CKD blood pressure CKD risk factor CKD risk CKD risk  & for increased morbidity and mortality in patients with chronic kidney disease.    \\

        \bottomrule
        \end{tabular} 
        }
    \end{center}
    \vspace{1ex}
\end{table*}

\appendixsection{Additional Results}
\label{sec:additional_results}

% \input{Tables/Subtype_Llama_Table}

% \subsection{Llama3.2 Results}
% \label{ssec:addition_llama_result}

To show generalization of our result, here we report the memorization results for a different model, Llama3.2~\cite{grattafiori2024llama3herdmodels}, in Table~\ref{tab:llama_mem}. 
As discussed in Section~\ref{ssec:prefix_vs_suffix} and~\ref{ssec:main_mem_def_pfl}, \mravgeqps still remains consistently higher than \mravgneqps across all tasks and algorithms with no consistent trends are observed for the impact of tasks and pFL algorithms on any memorization rates.

\begin{figure*}[htbp]
\centering
\includegraphics[scale=0.35]{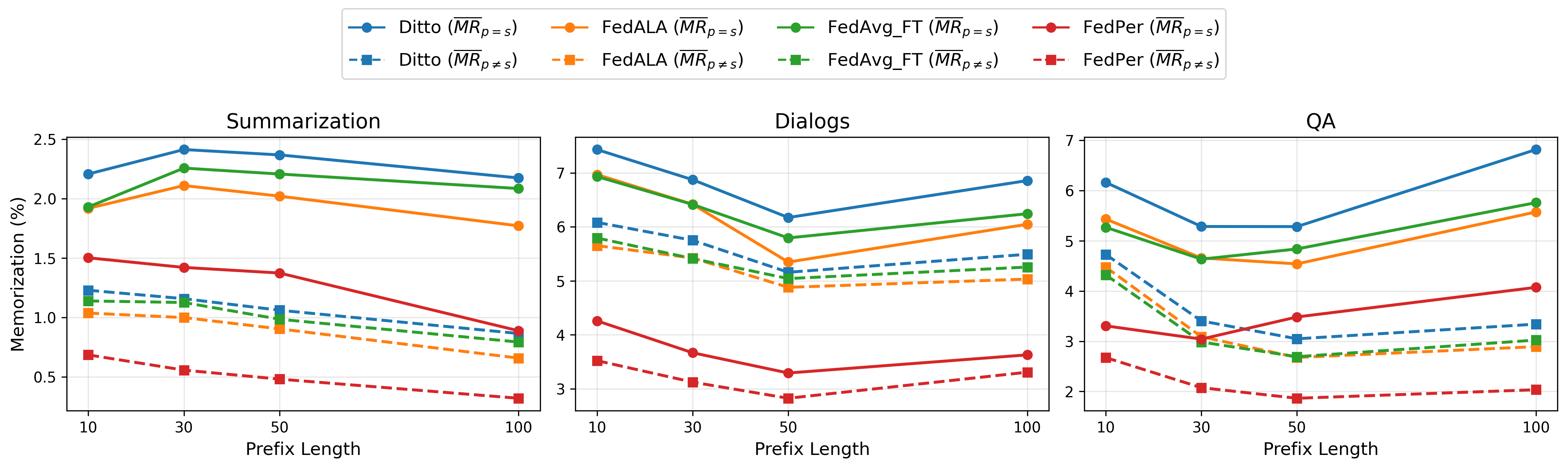}
\caption{Impact of prefix length on pFL memorization in Llama3.2-3B. The results show no clear trend indicating that prefix length affects memorization, similar to Qwen2.5-3B.}
\vspace{1ex}
\label{fig:prefix_length_llama}
% \end{figure*}
% % %%%%%%%%%%%%%%%%%%%

% % decoding method
% % %%%%%%%%%%%%%%%%%%%
% \begin{figure*}[htbp]
% \centering
\includegraphics[scale=0.35]{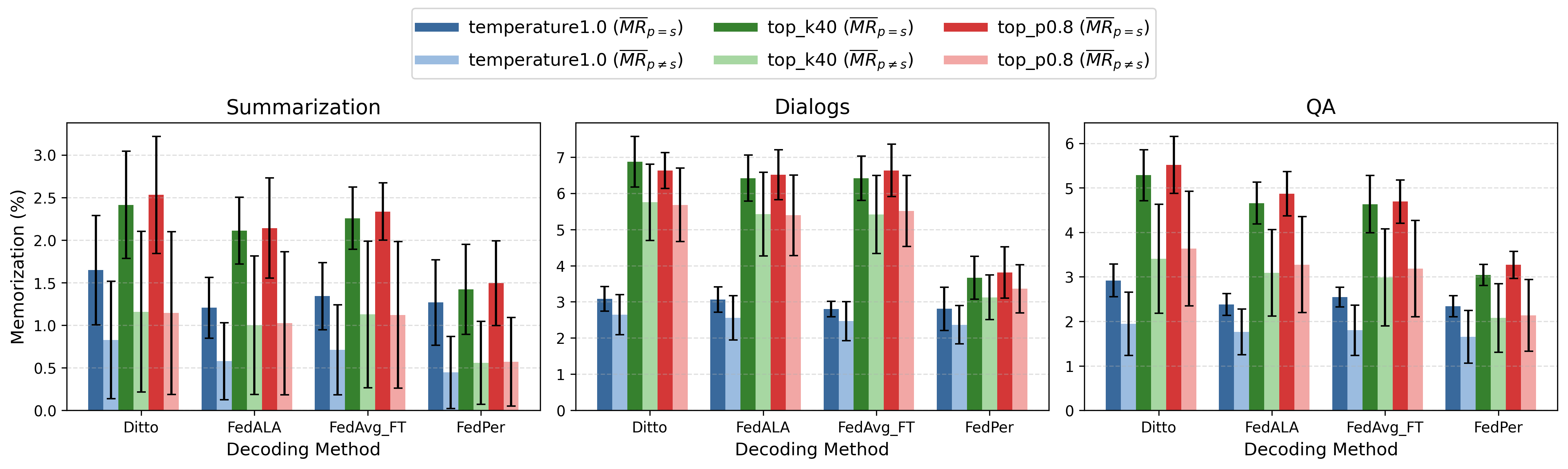}
\caption{Impact of decoding methods on pFL memorization in Llama3.2-3B. Both top-k and top-p decoding lead to high memorization rates, consistent with Qwen2.5-3B.}
\vspace{1ex}
\label{fig:decode_method_llama}
% \end{figure*}
% % %%%%%%%%%%%%%%%%%%%

% % communication round 
% % %%%%%%%%%%%%%%%%%%%
% \begin{figure*}[htbp]
% \centering
\includegraphics[scale=0.35]{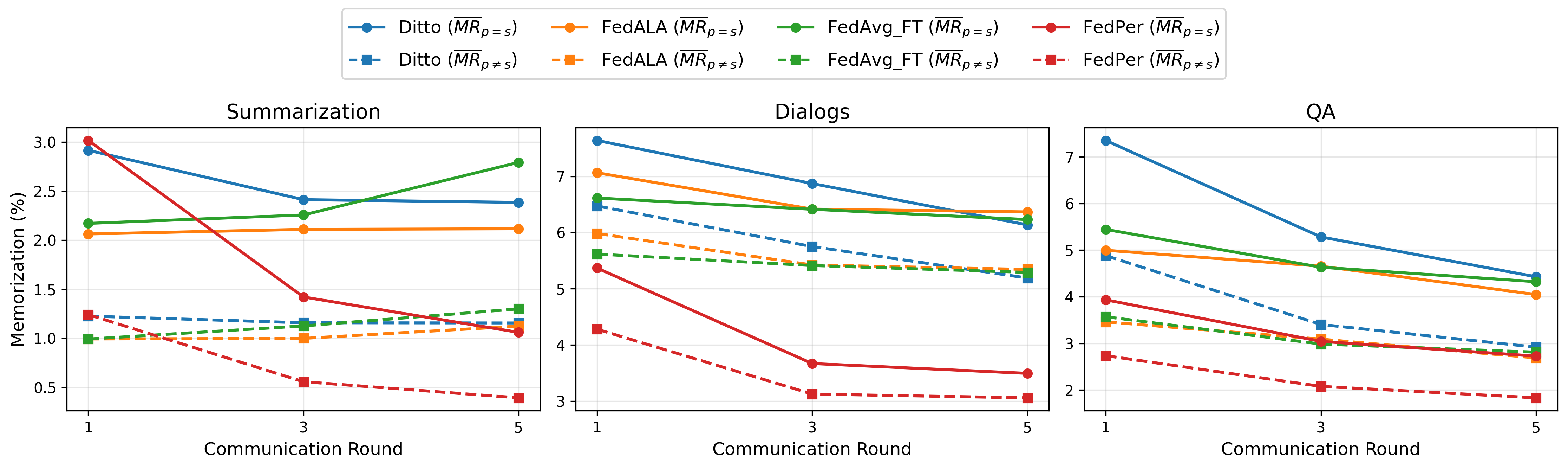}
\caption{Impact of Communication Round in pFL Memorization in Llama3.2-3B. No consistent pattern is observed between communication round and memorization, aligning with the results from Qwen2.5-3B.}
\vspace{1ex}
\label{fig:com_round_llama}
% \end{figure*}
% % %%%%%%%%%%%%%%%%%%%

% % model size 
% % %%%%%%%%%%%%%%%%%%%
% \begin{figure*}[htbp]
% \centering
\includegraphics[scale=0.35]{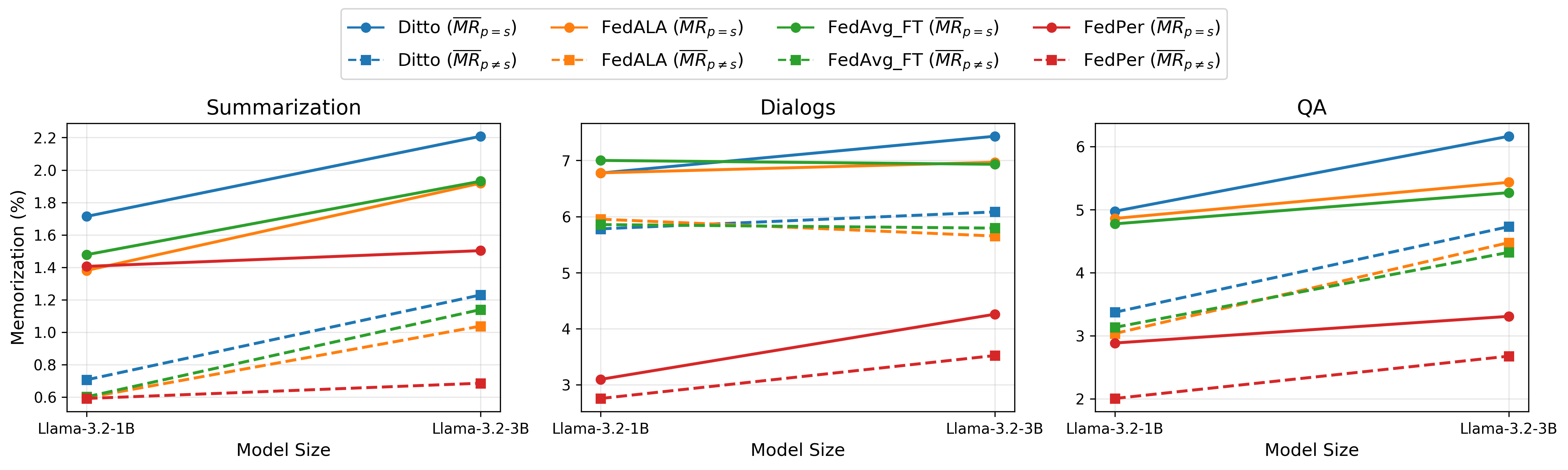}
\caption{Impact of Model Size in pFL Memorization in Llama3.2. The results do not reveal a clear relationship between model size and memorization, consistent with findings from Qwen2.5-3B.}
\vspace{-2ex}
\label{fig:model_size_llama}
\end{figure*}

Figures~\ref{fig:prefix_length_llama}, \ref{fig:com_round_llama}, and \ref{fig:model_size_llama} further indicate no observable trend for prefix length, communication round, and model size on memorization of Llama3.2.
In contrast, as shown in Figures~\ref{fig:decode_method_llama}, applying top-k and top-p decoding methods in Llama3.2 leads to higher memorization rates, which is similar to the trend in the Qwen2.5 models reported in Section~\ref{ssec:effect_hyperparameters}.

\begin{table*}[ht]
\small
\vspace{-2ex}
\caption{Memorization and performance of different personalized federated algorithms in Llama3.2-3B  (\%). The results show that \mreqps is higher than \mrneqps, consistent with Qwen2.5-3B.}
\label{tab:llama_mem}
% \vspace{-1ex}
\begin{center}
\begin{tabular}{cccc|c}  %l
\toprule
% Model  & 
Tasks & \makecell{Federated \\ Algorithm} &  \mreqps & \mrneqps & Performance \\
\hline
\hline

% \multirow{20}{*}{Qwen2.5-3B}

\multirow{4}{*}{Summarization}

& FedAvg-FT & 2.444 $\pm$ 0.417 & 0.657 $\pm$ 0.193 & 30.31 \\

& FedPer   & 1.353 $\pm$ 0.362 & 0.304 $\pm$ 0.190 & 31.00 \\

& Ditto    & 2.592 $\pm$ 0.552 & 0.652 $\pm$ 0.251 & 30.31 \\

& FedALA   & 2.257 $\pm$ 0.393 & 0.556 $\pm$ 0.191 & 30.85 \\

\hline

\multirow{4}{*}{Dialog}

& FedAvg-FT & 6.399 $\pm$ 0.844 & 5.086 $\pm$ 0.910 & 20.95 \\

& FedPer   & 3.662 $\pm$ 0.510 & 2.944 $\pm$ 0.555 & 20.24 \\

& Ditto    & 6.732 $\pm$ 0.893 & 5.446 $\pm$ 0.893 & 20.98 \\

& FedALA   & 6.354 $\pm$ 1.007 & 5.121 $\pm$ 0.995 & 20.51 \\

\hline

\multirow{4}{*}{QA}

& FedAvg-FT & 4.653 $\pm$ 0.629 & 2.425 $\pm$ 0.429 & 28.17 \\

& FedPer   & 3.131 $\pm$ 0.484 & 1.710 $\pm$ 0.381 & 27.51 \\

& Ditto    & 5.226 $\pm$ 0.789 & 2.806 $\pm$ 0.541 & 28.06 \\

& FedALA   & 4.586 $\pm$ 0.529 & 2.603 $\pm$ 0.434 & 28.33 \\
% \multirow{4}{*}{Classification}
% & FedAvg-FT & 0.000 $\pm$ 0.000 & 0.000 $\pm$ 0.000 & 83.98 \\
% & FedPer   & 0.003 $\pm$ 0.005 & 0.001 $\pm$ 0.002 & 83.54 \\
% & Ditto    & 0.011 $\pm$ 0.010 & 0.000 $\pm$ 0.000 & 83.87 \\
% & FedALA   & 0.000 $\pm$ 0.000 & 0.000 $\pm$ 0.000 & 85.06 \\

\hline
\bottomrule
\end{tabular}
\end{center}
\vspace{-2ex}
\end{table*}
%  prefix vs dataset
\begin{table*}[ht]
\small
\vspace{-2ex}
\centering
\caption{Spearman’s correlation between the similarity of prefixes and training data and memorization in Llama3.2-3B. The results indicate that memorization is correlated with training data similarity, similar to Qwen2.5-3B.}
\label{tab:pnd_similarity_llama}
% \vspace{-1ex}
\begin{center}
\begin{tabular}{c|c|c} 
\toprule
Tasks & \makecell{Federated \\ Algorithm} & Score \\
\hline
\hline

\multirow{4}{*}{Summarization}

& FedAvg-FT & 0.706 \\

& FedPer   & 0.735 \\

& Ditto    & 0.707 \\

& FedALA   & 0.683 \\

\hline

\multirow{4}{*}{Dialog}

& FedAvg-FT & 0.741 \\

& FedPer   & 0.731 \\

& Ditto    & 0.760 \\

& FedALA   & 0.734 \\

\hline

\multirow{4}{*}{QA}

& FedAvg-FT & 0.800 \\

& FedPer   & 0.794 \\

& Ditto    & 0.848 \\

& FedALA   & 0.788 \\

\hline
\bottomrule
\end{tabular}
\end{center}
\vspace{-3ex}
\end{table*}

% \subsection{Qwen2.5 Results}
% \label{ssec:addition_qwen_result}

% Figure~\ref{fig:pnd_consine} shows that the cosine similarity results exhibit a trend similar to the memorization patterns observed in Figure~\ref{fig:subtypes}.

% Llama ~~~~~

% prefix length 
% %%%%%%%%%%%%%%%%%%%
% %%%%%%%%%%%%%%%%%%%

% \input{Appendices/Additional_Results}

\appendixsection{Pretraining-Aware Results}
\label{sec:clean_results}
To investigate whether pretraining data affect memorization, we train OLMo-2-0425-1B on summarization, dialogue, and QA training data.
The summarization and QA training data are included in the pretraining dataset of OLMo-2-0425-1B, whereas the dialogue training data are not.
The results in Table~\ref{tab:clean_result} show that the memorization rate for the dialogue task is higher than those for summarization and QA. This suggests that training data from tasks not represented in the pretraining data may be more susceptible to memorization than data from tasks included in pretraining. However, as shown in Tables~\ref{tab:pattern_table} and~\ref{tab:llama_mem}, the memorization rates of Qwen2.5 and Llama 3.2 vary across models. Thus, whether training data are included in a model’s pretraining data may not be a reliable indicator of its memorization rate, warranting further investigation.

\begin{table}[t]
\centering
\caption{Impact of pFL memorization in OLMo-2-0425-1B.}
\label{tab:clean_result}

\begin{tabular}{lcccc}
\toprule
Task & Method & is in pretrained? & $MR_{p=s}$ & $MR_{p\neq s}$ \\
\midrule

Summarization
& FedPer & Yes
& 0.494 $\pm$ 0.026
& 0.432 $\pm$ 0.024 \\

\midrule

Dialog
& FedPer & No
& 4.795 $\pm$ 0.215
& 4.431 $\pm$ 0.162 \\

\midrule

QA
& FedPer & Yes
& 1.107 $\pm$ 0.055
& 1.085 $\pm$ 0.082 \\

% \midrule

% Classification
% & FedPer & Yes
% & 0.004 $\pm$ 0.003
% & 0.003 $\pm$ 0.004 \\

\bottomrule
\end{tabular}

\vspace{-2ex}
\end{table}

\appendixsection{Risk of Each Memorization Subtype}
\label{sec:appendix_risk}
We now examine what each memorization subtype means for privacy in practice.
To do so, we consider two realistic attackers who aim to extract the training suffixes of a victim pFL client:

\begin{description}
    \item[A1: External attacker.] An outsider who can query deployed personalized models through an API but cannot access their weights or training data.
    \item[A2: Malicious client.] A pFL participant who has its own training data and its own personalized model.
\end{description}

\noindent
We use the memorization rate of each subtype as a proxy for the privacy risk where a higher rate means that more of the victim's suffixes could potentially be recovered.
% Note that this is not the same as an extraction success rate, since an attacker would still need to identify which outputs contain memorized text.

For each attacker, the key question is whether it holds the victim's prefixes.
An attacker may obtain them, for example, from public data that the victim is known to train on or from leaked records.
As we show below, this capability largely determines the privacy risk.

\subsection{A1: External Attacker}
Suppose A1 holds the victim's prefixes.
It can then query either the victim's model (\mraaa) or another client's model (\mraba).
Our results show that both options lead to similar memorization rates, suggesting a comparable risk.
In other words, A1 may not need access to the victim's own API, as other clients' APIs can expose the victim's suffixes to a similar degree.

Now suppose A1 holds only another client's prefixes but not the victim's.
Querying any client's API (\mraab, \mrabb, and \mrabc) still leads to memorization of the victim's suffixes but at a noticeably lower rate.
Hence, this case therefore carries a lower privacy risk.

\subsection{A2: Malicious Client}
In the base case, A2 has no additional capability and uses its own prefixes on its own model to target the victim's suffixes (\mraab).
This attack is easy to carry out, since it needs nothing beyond what A2 already has, but it leads to a lower memorization rate.

The risk increases if A2 also obtains the victim's prefixes.
Using these prefixes on its own model (\mraba) leads to a higher memorization rate of the victim's suffixes, even though A2 never accesses the victim's model.

\subsection{Implications}
Both attackers point to the same conclusion: the victim's prefixes, not its personalized model, are the main source of privacy risk.
With these prefixes, an attacker may be able to recover the victim's suffixes through models other than the victim's, either another client's API (A1) or its own model (A2).
Restricting access to a client's personalized model may therefore not be sufficient; clients should also prevent their training data from leaking.
Table~\ref{tab:threat_model} summarizes these attack scenarios and their relative risk.

\begin{table}[t]
\centering
\caption{Attack scenarios, required capabilities, and corresponding memorization subtypes. Relative risk compares scenarios of the same attacker, based on the memorization rates in Table~\ref{tab:subtype_table}.}
\label{tab:threat_model}
\small
\begin{tabular}{llllc}
\hline
\textbf{Attacker} & \textbf{Extra capability} & \textbf{Model queried} & \textbf{Subtype} & \textbf{Relative risk} \\
\hline
A1 & Victim's prefixes         & Any  & \mraaa, \mraba          & Higher \\
   & Another client's prefixes & Any  & \mraab, \mrabb, \mrabc  & Lower  \\
\hline
A2 & None                      & Own  & \mraab                  & Lower  \\
   & Victim's prefixes         & Own  & \mraba                  & Higher \\
\hline
\end{tabular}
\end{table}

\clearpage

\begin{multicols}{2}
\begin{acknowledgments}
We are grateful for computational resources supported by NSTDA Supercomputer center (ThaiSC) and the National e-Science Infrastructure Consortium for their support of computing facilities for this work.
\end{acknowledgments}

\bibliographystyle{compling}
% \bibliography{COLI_template}
% \bibliographystyle{acl_natbib}
\bibliography{tacl2021}
% \bibliography{anthology}
% \bibliography{COLI_template}
\end{multicols}

\end{document}